%% file: iclr2027_conference.tex
\documentclass{article} % For LaTeX2e
\usepackage{iclr2027_conference,times}

\usepackage{hyperref}
\usepackage{url}
\input{math_commands.tex}

\usepackage{booktabs}
\usepackage{amsfonts}
\usepackage{nicefrac}
\usepackage{microtype}
\usepackage{xcolor}
\usepackage{tcolorbox}
\usepackage{listings}
\usepackage{enumitem}
\usepackage{courier}
\usepackage{multirow}
\usepackage[table]{xcolor}
\usepackage[belowskip=0pt, aboveskip=4pt]{caption}
\usepackage{wrapfig}
\usepackage{amsmath}
\usepackage{subcaption}
\usepackage{tabularx}
\tcbuselibrary{breakable}

\newcommand{\Agentic}{SeeTheFlow}
\newcommand{\AlwaysOn}{SeeTheFlow-Always}
\newcommand{\Iterate}{SeeTheFlow-ImageCritique}
\newcommand{\rev}[1]{#1}

\title{SeeTheFlow: Structure-Guided Flowchart Parsing}

\author{
  Ali Ansari, Yasmin Mohammadi, Longin Jan Latecki, and Eduard Dragut \\
  Department of Computer and Information Sciences \\
  Temple University \\
  Philadelphia, PA 19122, USA \\
  \texttt{\{ali.ansari, z.mohammadi, latecki, edragut\}@temple.edu}
}

\iclrfinalcopy 

\makeatletter
\def\@oddhead{\vbox{\hbox to\textwidth{\hfill Preprint \hfill}\vskip 3pt \hrule height 0.4pt}}
\def\@evenhead{\vbox{\hbox to\textwidth{\hfill Preprint \hfill}\vskip 3pt \hrule height 0.4pt}}
\makeatother

\begin{document}

\maketitle

\begin{abstract}
Flowchart parsing requires vision-language models (VLMs) to recover not only textual and visual content but also the underlying topology. VLMs performance degrades sharply as diagrams become larger and more densely connected. Existing approaches primarily rely on visual reasoning or additional VLM inference, while the benefit of explicitly supplying externally extracted structure remains less explored. We introduce \textbf{SeeTheFlow}, a VLM-training-free framework that extracts an explicit structural prior from flowchart images using deterministic Computer Vision and OCR, then conditions a VLM on this prior through a lightweight, cost-aware router that intervenes only on diagrams likely to benefit. {On four of six VLM backbones}, SeeTheFlow improves connection weighted F1 by up to 30 percentage points on large, structurally complex diagrams and by 11.2 points on real-world flowcharts, while invoking a second VLM inference on only roughly one-third of inputs rather than applying structural guidance unconditionally. We further introduce a 1,200-instance benchmark with controlled structural complexity, isolating diagram topology from lexical and rendering variation. Our results show that explicit, selectively applied structural evidence can improve robustness to structural complexity while avoiding the cost of additional inference on every diagram. 
Our code and data are publicly available at \url{https://anonymous.4open.science/r/SeeTheFlow_ICLR-0502}. 
\end{abstract}

\section{Introduction}
Flowcharts are visual artifacts for representing procedural logic and workflows across domains such as software engineering, business process modeling, and education~\cite{arbaz2024genflowchart, deka2025flowchart2mermaid}. Unlike natural images, their meaning depends not only on recognizing textual labels and visual symbols but also on recovering how these elements are connected. A model can correctly recognize every node yet produce an incorrect interpretation if it misses a connection or follows the wrong branch. Thus, flowchart understanding requires recovering the underlying topology together with its visual and textual content.

Despite their visual reasoning capabilities, Vision-Language Models (VLMs) struggle with flowcharts as structural complexity increases~\cite{kahou2017figureqa, masry2022chartqa,peng2023kosmos,yang2023set,ye2024effective}. Existing benchmarks such as FlowLearn~\cite{pan2024flowlearn} and FlowVQA~\cite{singh2024flowvqa} show that strong VLMs perform well on simpler diagrams but degrade as nodes, connections, and structural dependencies increase. This suggests a limitation beyond visual recognition: \textit{image-only VLMs have difficulty recovering global structure as diagrams become larger and denser}. The output may remain plausible and contain correctly recognized labels while its edges and control flow are wrong. This motivates our question: \textit{Can we provide a model with structural information that is difficult to recover directly from the image?}

We introduce \emph{\Agentic{}}, a VLM-training-free framework that combines an off-the-shelf VLM with a deterministic CV/OCR-derived structural prior capturing candidate nodes and their spatial and connectivity structure, and optional graph verification. Simple diagrams may be handled adequately by image-only inference, whereas complex diagrams can benefit from structural guidance. Because the prior can be unreliable and an additional VLM call is not always beneficial, a lightweight SVM router uses inexpensive CV/OCR features to decide whether to retain the image-only result or invoke a structure-conditioned call (Section~\ref{sec:adaptive}), avoiding unnecessary inference and its associated cost. When invoked, the VLM receives both the image and structural guidance, while a verifier identifies structural inconsistencies in the predicted graph and provides targeted feedback for refinement. We compare \AlwaysOn{}, which always provides the prior, with \Iterate{}, which performs image-only iterative refinement, to isolate contribution of structural guidance (Section~\ref{sec:ablations}).

Our central finding is that structural guidance is particularly effective on large, highly connected flowcharts. For Claude and GPT-5.5, \Agentic{} improves CW-F1 by approximately 30 pp on these diagrams. The gains persist when node labels are randomized or permuted, indicating that they are not chiefly driven by textual semantics. On real-world diagrams, however, inaccurate structural guidance can reduce performance, motivating selective routing. Ground-truth routing reaches 48.8 CW-F1 compared with 44.7 for the learned router, indicating remaining headroom in predicting when structural guidance will help. We make the following contributions:

\begin{itemize}[leftmargin=*, topsep=0pt]

\item We introduce \Agentic{}, a VLM-training-free framework combining a CV/OCR-derived structural prior, optional graph verification, and adaptive routing with an off-the-shelf VLM.

\item We show that structural guidance improves CW-F1 by about 30 pp for Claude and GPT-5.5 on large, highly connected flowcharts.

\item We introduce a controlled benchmark of 1,200 flowcharts spanning 200 domains and six structural conditions, with graph-structured ground truth for evaluating diagram size and structural complexity.

\item We show that the benefits of structural guidance persist under controlled label perturbations, indicating that the gains are not primarily due to textual semantics.

\item We show that adaptive routing concentrates intervention on complex diagrams, from $4\%$ of small diagrams to $79\%$ of large diagrams, achieving $44.7$ CW-F1 with an average of {$1.33$ router-only VLM calls} per diagram, compared with $48.8$ for a ground-truth oracle that selects the better inference strategy.
\end{itemize}

\section{Related Work}

\input{Sections/relatedwork}

\begin{wrapfigure}{r}{0.55\textwidth}
\vspace{-15pt}
    \centering
    \includegraphics[width=\linewidth]{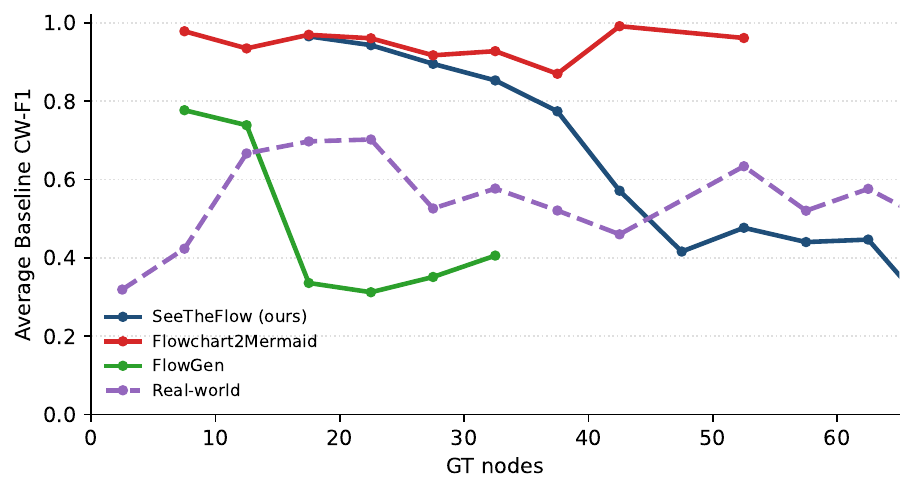}
    \caption{Baseline F1 by gold node count, micro-averaged across Claude-4.6, GPT-5.5, and Gemini-3.5 on SeeTheFlow, Flowchart2Mermaid, and FlowGen.}
    \label{fig:dataset_results}
\vspace{-10pt}
\end{wrapfigure}

\section{Dataset}
\label{sec:dataset}

\textbf{Existing Benchmarks and Their Limitations.}
We consider two widely used flowchart datasets: \textit{Flowchart2Mermaid}~\cite{deka2025flowchart2mermaid} (1,800 flowcharts) and \textit{FlowGen}~\cite{flowgen} (12,000 diagrams). \textit{Flowchart2Mermaid} consists primarily of simple, near-linear diagrams with a limited set of node shapes, and models can score well without being stress-tested under high structural complexity. \textit{FlowGen} contains structurally complex diagrams, but node labels are randomly assigned within broad domains and lack semantic coherence, conflating structural difficulty with lexical inconsistency. We also evaluated \textit{FlowVQA}~\cite{singh2024flowvqa} across commercial models on instances with more than 30 nodes; however, the evaluated models achieved near-perfect scores approaching 1.0. This performance sharply contrasts with results on datasets of comparable structural complexity, suggesting potential benchmark contamination. Consequently, we exclude \textit{FlowVQA} from our primary benchmark suite. Full results are reported at Appendix \ref{app:flowvqa}.

We also evaluate transfer to real-world flowcharts from FlowSight~\cite{flowsight2025}, FC Detection~\cite{fcdetection2025,omasa2025arrow}, and FlowCE~\cite{zhang2024flowce}. We manually filter each source to retain node-and-edge flowcharts, excluding icon and emoji collages. Automatic CW-F1 evaluation uses approximately 1,000 FlowSight images with author-provided Mermaid diagrams as ground truth. The 182 FC-Detection and FlowCE files contain candidate Mermaid representations and are used only for diagnostics and release, not quantitative evaluation. These real-world images also introduce photographic noise and difficult OCR conditions, under which inaccurate structural priors may mislead the VLM.

\textbf{Our synthetic dataset (\Agentic{}).}
We introduce a synthetic 1200-instances suite with coherent labels and controlled topology. Each of 200 domains is instantiated under six structural conditions (Easy/Medium/Hard $\times$ with/without subgraphs), so difficulty variants are \emph{controlled structural perturbations of shared domains}, not independent semantic samples. Diagrams are generated with GPT-5~\cite{singh2025openai} under explicit node/connectivity constraints; Figure~\ref{fig:dataset_results} compares size coverage to Flowchart2Mermaid/FlowGen and includes a size-stratified real Baseline curve. 

We define three difficulty levels: \textbf{Easy} ($\geq$15 nodes/edges, near-linear), \textbf{Medium} ($\geq$25 nodes/edges, moderate branching), and \textbf{Hard} ($\geq$35 nodes/edges, dense nested control flow), plus terminals, cylinders, and hierarchical subgraphs underrepresented in prior benchmarks. The difficulty levels also differ structurally: harder diagrams contain more loops, nested branches, and re-convergent paths, rather than differing only in node count.

\textbf{Dataset diagnostics.}
The Easy, Medium, and Hard conditions differ in structural complexity, not merely diagram size. As difficulty increases, the average number of loops rises from 0.92 to 3.85, branches from 3.97 to 7.16, nested control-flow structures from 7.79 to 25.64, and reconvergent paths from 2.68 to 5.46. Sampled SBERT and Levenshtein similarities remain low ($\approx0.08$ and $0.20$, respectively), indicating variation across diagram instances. Detailed results appear in Appendix~\ref{app:dataset}.

\section{Evaluation Metrics}
Prior work evaluated flowchart understanding using triplet-based metrics. A flowchart is represented as a set of triplets encoding labeled edges $(A, X, B)$, connectivity $(A, \texttt{connectedTo}, B)$, and subgraph membership $(A, \texttt{partOf}, B)$. However, these metrics do not fully capture structural errors, such as missing node shapes or incorrect connectivity. We nonetheless report triplet-based results in Appendix~\ref{app:full_results} for a comprehensive comparison with prior work.

We instead propose \textit{Coverage-Weighted F1 (CW-F1)} as our primary metric for evaluating graph recovery. To compare predicted and ground-truth graphs, we construct a weighted bipartite graph between their nodes using fuzzy label similarity and apply the Hungarian algorithm to obtain a one-to-one correspondence map $M$. \textit{Node Coverage} (NC $= |M| / |\mathcal{V}_\text{gt}|$) measures the proportion of ground-truth nodes recovered. We also report \textit{Structural F1} over edges (ignoring labels). CW-F1 scales edge precision and recall by node coverage:

\vspace{-10pt}
\begin{equation}
\label{eq:cwf1}
    \text{CW-F1} = \frac{2 \cdot \text{P}_\text{cw} \cdot \text{R}_\text{cw}}{\text{P}_\text{cw} + \text{R}_\text{cw}}, \quad
    \text{P}_\text{cw} = \frac{|\mathcal{E}_\text{correct}|}{|\mathcal{E}_\text{pred}|} \cdot \text{NC}, \quad
    \text{R}_\text{cw} = \frac{|\mathcal{E}_\text{correct}|}{|\mathcal{E}_\text{gt}|} \cdot \text{NC}
\end{equation}
\vspace{-10pt}

This simplifies to $\text{CW-F1} = \text{NC} \times \text{Edge-F1}$, with $\text{P}_{\text{cw}}=0$ when $|\mathcal{E}_{\text{pred}}|=0$. By incorporating node coverage, CW-F1 penalizes missing nodes in addition to errors in the recovered connections. Because node alignment $M$ is based on label similarity, CW-F1 does not directly measure shape or subgraph recovery. Node matching uses edit-similarity thresholds of $0.90$ for labels and $0.70$ for assignment. These thresholds were selected to balance strict label fidelity against tolerance for minor OCR noise, consistent with common practice in fuzzy graph-matching evaluation. We report NC, Edge-F1, and shape and subgraph metrics in Appendix~\ref{app:real_combined}, while Section~\ref{sec:robustness} examines sensitivity to semantic label cues by randomizing or permuting labels without changing the diagram layout.

\input{Sections/method-ed}
\input{Sections/results-ed}
\input{Sections/ablation-ed}

\section{Conclusion}
\label{conclusion}

We introduced \Agentic{}, a VLM-training-free framework that provides VLMs with a sanitized CV/OCR-derived structural prior and uses a lightweight SVM router to invoke additional inference selectively. Structural guidance yields substantial gains on large flowcharts, improving CW-F1 by $30.5$ pp for Claude and $30.2$ pp for GPT-5.5 on diagrams with more than 40 nodes. {Label-perturbation experiments indicate that image-only decoding relies heavily on semantic label cues, while structure-conditioned decoding remains comparatively stable; a separate edge-removal ablation further shows that much of the scaffold gain is carried by OCR/node evidence rather than recovered edges alone.} The framework also improves performance on real-world flowcharts, while our analysis identifies prior reliability and VLM-specific behavior as important factors in determining when structural guidance is beneficial. By intervening on $4\%$ of small diagrams and $79\%$ of large ones, the router concentrates structural guidance where it is most beneficial, {averaging $1.33$ router-only VLM calls pooled ($1.79$ on large diagrams)}. More broadly, selective inference offers a path toward more resource-efficient AI, reducing unnecessary VLM calls and their associated computational and energy costs.

\textbf{Limitations.} The structural prior relies on CV/OCR extraction, which can be unreliable on noisy real-world diagrams. The gap to the reliability oracle ($67.0$ vs.\ $69.5$ CW-F1) indicates room for improved prior-quality estimation. The router is trained across backbones and does not account for VLM-specific responses to structural guidance. {Llama/Qwen regressions appear dominated by output-format failures, motivating backbone-aware routing as future work}. {Topology recovery is the contribution studied here; downstream VQA over predicted graphs and separate human preference studies remain future work.} Finally, although our synthetic benchmark covers a range of structural complexities, it cannot fully capture real-world visual diversity, potentially contributing to greater uncertainty in the real-world results.

\subsection*{AI use statement}
Large language models were used to generate SeeTheFlow synthetic datasets, edit text and code, and improve chart readability. All data, analysis, and conclusions are the authors' own.

\subsection*{Ethics statement}
This work studies automated parsing of flowchart diagrams for documentation and accessibility. We do not collect personal identifiers. Synthetic diagrams are LLM-generated with domain-coherent labels; real diagrams are drawn from publicly available sources (including GitHub-crawled FlowSight images) curated for research evaluation and may depict organizational or proprietary workflows present in public repositories. Risks are limited to over-reliance on OCR/CV priors for safety-critical procedures; we report failure modes and do not claim domain-general always-on edge priors.

\subsection*{Reproducibility statement}
We release pipeline code, CoR/eval runners, prior-quality repair, prompts (Appendix~\ref{app:prompts}), the cost-aware router (Appendix~\ref{app:triggering}), a static synthetic eval snapshot, and generators (Appendix~\ref{app:release}). The organized 1{,}182-pair real corpus, paired FlowSight Mermaid for all-size and hard subsets, CW-F1/GED scripts, and per-diagram prior-regime debug fields are documented.

\bibliography{iclr2027_conference}
\bibliographystyle{iclr2027_conference}

\appendix
\input{Sections/appendix}

\end{document}

%% file: math_commands.tex
\usepackage{amsmath,amsfonts,bm}

\def\eqref#1{equation~\ref{#1}}
\def\1{\bm{1}}

\DeclareMathAlphabet{\mathsfit}{\encodingdefault}{\sfdefault}{m}{sl}
\SetMathAlphabet{\mathsfit}{bold}{\encodingdefault}{\sfdefault}{bx}{n}

%% file: Sections/relatedwork.tex
Flowchart understanding has progressed from segmentation- and OCR-based pipelines~\cite{arbaz2024genflowchart,shukla2023towards} to VLM-based approaches. Benchmarks such as FlowchartQA~\cite{tannert2023flowchartqa}, FlowVQA~\cite{singh2024flowvqa}, and FlowLearn~\cite{pan2024flowlearn} examine flowchart interpretation and reasoning, with studies reporting performance degradation as diagram complexity increases~\cite{flowgen}. Related challenges arise in broader diagram-understanding tasks, including ChartQA~\cite{masry2022chartqa} and FigureQA~\cite{kahou2017figureqa}.

General-purpose VLMs~\cite{openai2023gpt4v,google2023gemini,liu2023llava,bai2023qwenvl} provide a foundation for diagram understanding, but recovering relationships among visual elements remains challenging. Recent approaches address this problem through region-based reasoning~\cite{li2025chain}, arrow-guided interpretation~\cite{omasa2025arrow}, attention-based grounding~\cite{esmaeilkhani2026direct}, textual intermediate representations~\cite{ye2025beyond}, diagram-to-Mermaid conversion~\cite{deka2025flowchart2mermaid}, and edge-map augmentation~\cite{dou2026edgeflow}. These methods introduce different forms of guidance: TEXTFLOW represents diagram information in text for subsequent reasoning, while EdgeFlow and arrow-guided approaches emphasize visual cues for recovering connections.

A complementary line of research uses tools and iterative feedback to improve model outputs, from tool-using agents~\cite{schick2023toolformer,yao2023react} to self-refinement approaches that identify and correct generated errors~\cite{shinn2023reflexion,madaan2023selfrefine,gupta2023visual,gou2023critic}. In diagram understanding, such feedback can support repeated interpretation or revision of an initially predicted structure, motivating our use of external structural evidence and verification alongside visual inference.

\Agentic{} builds on these directions by providing the VLM with an explicit graph-structured prior extracted from the flowchart image. Unlike visual edge or arrow cues, the prior represents the recovered topology as a graph that can be inspected and corrected before being supplied to the VLM. Rather than applying structural guidance to every diagram, \Agentic{} also determines when an additional structure-conditioned inference call is warranted. Our evaluation examines how the benefit of this guidance varies with diagram complexity and prior reliability, and whether adaptive routing can reduce the additional inference cost. The framework uses off-the-shelf VLMs without task-specific fine-tuning.

%% file: Sections/method-ed.tex
\section{Methodology}
\label{sec:method}

\begin{figure}[t]
\centering
\includegraphics[width=0.9\linewidth]{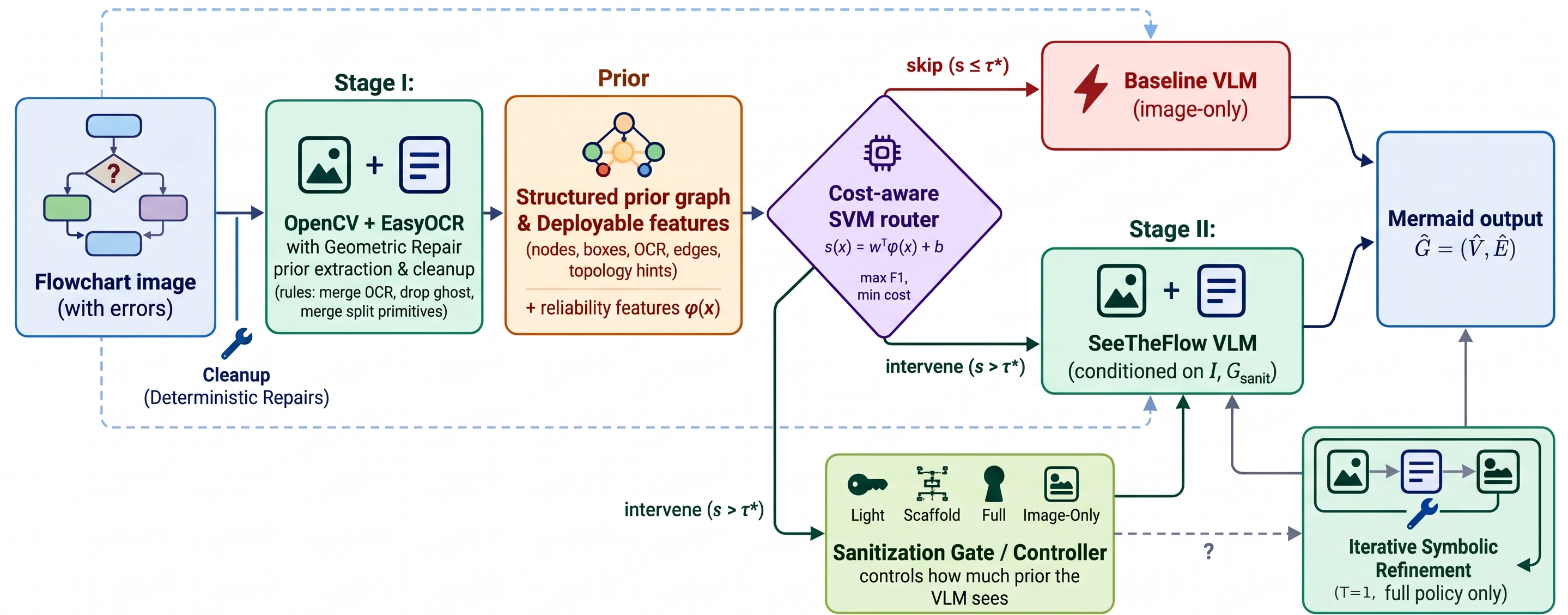}
\caption{SeeTheFlow pipeline. A CV/OCR pass extracts structural prior and routing features. The router selects image-only or structure-conditioned inference, with optional verification.}
\label{fig:pipeline}
\vspace{-15pt}
\end{figure}

In this section, we present the three components of \emph{\Agentic{}} (Figure~\ref{fig:pipeline}). Given a flowchart image $\mathcal{I}$, the framework predicts its graph representation $\hat{\mathcal{G}}=(\hat{\mathcal{V}},\hat{\mathcal{E}})$, comprising the diagram's nodes and directed connections. First, deterministic CV/OCR operations construct an approximate structural prior $\mathcal{G}_{\mathrm{prior}}$. Second, an adaptive router determines whether to retain the image-only prediction or invoke an additional, structure-conditioned VLM call. Third, when full structural guidance is selected, optional verification and refinement address potential inconsistencies in the predicted graph.

To isolate the source of any gain, we define an ablation ladder used throughout Section~\ref{sec:ablations}: Baseline (single-pass image-only decoding), \Iterate{} (an inference-control ablation: the VLM iteratively revises its own prior prediction using only the image, with no external structural representation), \AlwaysOn{} (the structural prior exposed unconditionally, no routing or verification), and \textbf{\Agentic} (routed Prior+Verify). \Iterate{} and \Agentic{} both use iterative calls; comparing them isolates whether gains come from extra inference or from the structural prior itself. Full prompts and protocol appear in Appendix~\ref{app:triggering}.

%-----------------------------------------------------------------------
\subsection{Structural Prior Construction}
\label{sec:pairing}
%-----------------------------------------------------------------------

Given an image $\mathcal{I}$, \Agentic{} constructs an approximate graph $\mathcal{G}_{\mathrm{prior}} = (\mathcal{V}_{\mathrm{prior}},\mathcal{E}_{\mathrm{prior}})$ using deterministic visual operations. OpenCV~\cite{bradski2000opencv} detects graphical elements, EasyOCR~\cite{easyocr} extracts text, and spatial heuristics associate labels with nodes and recover their connections.

The extracted graph may contain errors caused by fragmented shapes, overlapping contours, or incorrect associations between text and graphical elements. We apply three rules to correct common extraction errors: (i) merge horizontally overlapping OCR tokens separated by a vertical gap below $\delta_y$; (ii) remove spurious contours without associated text that overlap more than two neighboring contours; and (iii) merge fragmented shapes, such as cylinders detected as separate rectangles and ellipses. The resulting graph approximates the diagram's topology but may still contain missing or incorrect elements and connections. Thus, we treat $\mathcal{G}_{\mathrm{prior}}$ as supplementary evidence rather than ground truth. Before supplying the prior to the VLM, a sanitization policy determines how much structural information to expose. The policy supports four settings: \emph{light}, \emph{scaffold}, \emph{full}, and \emph{image-only}. These settings vary the amount of structural guidance, including the option to retain image-only inference. The VLM is instructed to prefer the image when it conflicts with the supplied prior, although this does not guarantee that incorrect structural information will be disregarded. The same CV/OCR pass produces the features used by the adaptive router. Both the structural prior and the routing features are obtained without access to the ground-truth graph.

%-----------------------------------------------------------------------
\subsection{Adaptive Structural Guidance}
\label{sec:adaptive}
%-----------------------------------------------------------------------

Structural guidance is not universally beneficial: simple flowcharts may already parse correctly from the image alone, while an inaccurate prior can introduce errors, particularly on noisy real-world images, and applying an extra structure-conditioned VLM call to every input adds cost and may reduce accuracy. We address this tradeoff with an adaptive router that chooses between the image-only prediction and an additional structure-conditioned call.

\textbf{Routing features.}
For each input image $\mathcal{I}$, the CV/OCR pass produces a feature vector $\phi(\mathcal{I})$. Its features include estimated node and edge counts, the edge-to-node ratio, source and sink counts, chain structure, the fraction of nodes without recognized text, and the isolation rate. These features characterize the extracted structure and provide inexpensive indicators of diagram complexity and prior quality. Ground-truth node counts, topology, evaluation annotations, and corpus identity are not used as routing inputs.

\textbf{Learning the routing decision.}
To train the router, we evaluate both inference strategies on each training diagram: image-only inference and structure-conditioned inference. Let their respective CW-F1 scores on image $\mathcal{I}_i$ be
$F1_{\mathrm{base}}(\mathcal{I}_i)$ and
$F1_{\mathrm{agent}}(\mathcal{I}_i)$.
The observed improvement from structural guidance is
$
\Delta_i =
F1_{\mathrm{agent}}(\mathcal{I}_i)
-
F1_{\mathrm{base}}(\mathcal{I}_i).
$
We train a linear support vector machine (SVM) to predict whether this improvement exceeds a threshold $\varepsilon=0.02$. The training label is
$
y_i = \mathbf{1}[\Delta_i>\varepsilon].
$
Thus, the router classifies whether structural guidance is likely to improve CW-F1 beyond this threshold rather than predicting the exact improvement. We also evaluate an RBF-kernel SVM, SVR on the predicted improvement, logistic regression, and a simple size threshold. 

The routing features do not depend on the VLM, although the observed improvements do. Hence, we train one router using paired outcomes collected across models rather than fitting a separate router for each model. Training, validation, and test sets use a group-aware 60/20/20 split by underlying diagram. Different renderings or perturbations of the same diagram are kept within the same split. We repeat the evaluation over 30 splits; further details appear in Appendix~\ref{app:triggering}.

\textbf{Cost-aware routing.}
The trained SVM assigns each image a score
$
s(\mathcal{I}) =
w^\top\phi(\mathcal{I})+b.
$
A threshold $\tau$ determines whether structural guidance is invoked:

\vspace{-5pt}
\begin{equation}
r_{\tau}(\mathcal{I}) =
\begin{cases}
\text{SeeTheFlow}, & s(\mathcal{I})>\tau,\\
\text{Baseline}, & \text{otherwise}.
\end{cases}
\label{eq:router}
\end{equation}
\vspace{-5pt}

Each diagram first receives an image-only VLM prediction. If the router selects \Agentic{}, an additional structure-conditioned call is made; otherwise, the image-only result is retained. For a set of $n$ diagrams, the resulting average CW-F1 is

\vspace{-5pt}
\begin{equation}
F1_{\mathrm{routed}}(\tau)
=
\frac{1}{n}\sum_{i=1}^{n}
\left(
\mathbf{1}[s(\mathcal{I}_i)>\tau] F1_{\mathrm{agent}}(\mathcal{I}_i)
+
\mathbf{1}[s(\mathcal{I}_i)\leq\tau] F1_{\mathrm{base}}(\mathcal{I}_i)
\right).
\label{eq:routed-f1}
\end{equation}
\vspace{-5pt}

The fraction of diagrams receiving the additional structure-conditioned call is
$
C(\tau)=
\frac{1}{n}
\sum_{i=1}^{n}
\mathbf{1}[s(\mathcal{I}_i)>\tau].
\label{eq:call-cost}
$
We select the routing threshold on the validation set by balancing prediction quality against the rate of structure-conditioned intervention:

\vspace{-5pt}
\begin{equation}
\tau^\star =
\arg\max_{\tau}
\left[
F1_{\mathrm{routed}}(\tau)
-
\lambda C(\tau)
\right],
\qquad
\lambda=0.05.
\label{eq:utility}
\end{equation}
\vspace{-5pt}

Here, $\lambda$ assigns a relative cost to invoking an additional structure-conditioned call; it is not a monetary cost. We evaluate the quality--cost tradeoff across routing thresholds in Figure~\ref{fig:priorvlm_tradeoff}. The measure $C(\tau)$ captures the intervention rate. \rev{We report router-only call counts separately from optional refinement: every diagram receives one image-only call, and routed diagrams receive an additional structure-conditioned call, so mean router-only calls is $1+C(\tau)$ (approximately $1.33$ pooled; Appendix~\ref{app:triggering}).}

%-----------------------------------------------------------------------
\subsection{Verification and Refinement}
%-----------------------------------------------------------------------

When full structural guidance is selected, \Agentic{} can further refine the predicted graph using feedback from deterministic structural checks. At iteration $t$, the verifier compares the current prediction $\hat{\mathcal{G}}^{(t)}$ with the structural prior $\mathcal{G}_{\mathrm{prior}}$, checking for five common flowchart-convention violations: missing nodes, isolated nodes, decision nodes with fewer than two outgoing edges, unusual source/sink counts, and bidirectional edges. These checks reflect common conventions rather than universal constraints, and a deviation does not necessarily indicate an error, since the prior itself may be inaccurate.

\rev{The symbolic checker identifies violations; it does not itself edit the Mermaid graph. The refinement call receives the original image, the previous Mermaid prediction, and the violation list, and is instructed to fix only those issues while treating the image as primary truth.} A revision is accepted only if it can be parsed, removes no edges, deletes at most two nodes, and introduces no additional check violations; otherwise, the previous prediction is retained. This conservative rule protects recovered structure but may reject valid corrections that require removing incorrect nodes or edges. \rev{Limited diagnostics on Claude hard\_no\_sub provide no evidence that the no-edge-deletion rule accounts for the rise in spurious connections (Appendix~\ref{app:prior_params}).} Refinement is limited to $T=1$ additional VLM calls and is enabled only under full structural guidance. \rev{We treat router-only deployment (mean $1.33$ calls) as the default efficient setting; refinement is an optional add-on whose call cost is policy-dependent and is not folded into the router-only average in Table~\ref{tab:combined_comparators}.}

%% file: Sections/results-ed.tex
\section{Results and Analysis}
\label{sec:results}

Our central finding is that structural guidance becomes more valuable as flowcharts grow in structural complexity. Image-only VLM performance declines as diagrams become larger and more connected, while \Agentic{} reduces this decline by providing an explicit structural prior. However, the benefit depends on the reliability of the prior and the VLM's ability to use it. These findings motivate selective structural guidance rather than applying the prior to every diagram.

We first examine how structural guidance affects performance across diagram complexity and inference cost, followed by differences across VLMs and real-world diagrams. We then use label perturbations and error analysis to investigate the sources of these gains.

\begin{table}[t]
\centering
\small
\caption{Inference cost and CW-F1 over Baseline, averaged across Claude-4.6, GPT-5.5, and Gemini-3.5. \rev{Synthetic cells report absolute Baseline${\to}$\Agentic{} CW-F1 with $\Delta$ in parentheses (reliable-backbone matched pool). Real-world columns report $\Delta$; the verified FlowSight absolute is $54.0{\to}60.8$ (Appendix~\ref{app:real_combined}).} Latency is estimated from VLM calls, except for \Agentic{}, which uses measured latency. \rev{Router-only mean calls are $1.33$ pooled and $1.79$ on large diagrams; optional refinement is reported separately.}}
\label{tab:combined_comparators}
\resizebox{\linewidth}{!}{%
\begin{tabular}{lrrrrrr}
\toprule
& \multicolumn{2}{c}{\textbf{Cost Metrics}} & \multicolumn{2}{c}{\textbf{Synthetic}} & \multicolumn{2}{c}{\textbf{Real-World $\Delta$}} \\
\cmidrule(lr){2-3} \cmidrule(lr){4-5} \cmidrule(lr){6-7}
& \textbf{VLM Calls} & \textbf{Latency(s)} & \textbf{Pooled} & \textbf{Large ($>$40)} & \textbf{Pooled} & \textbf{Large ($>$30)} \\
\midrule
\AlwaysOn{} (ours) & $2.0$ & $\approx 42$ & +21.0 & +27.9 & +2.8 & +0.6 \\
\Iterate{} (ours) & $2.0$ & $\approx 28$ & +11.9 & +16.5 & -1.5 & -0.7 \\
\textbf{\Agentic{} (ours)} & \rev{1--2 (avg $1.33$)} & \rev{21--42 (avg $\approx$28)} & \rev{$43.7{\to}57.9$ ($+14.2$)} & \rev{$35.1{\to}61.2$ ($+26.1$)} & \textbf{+11.2} & \textbf{+11.6} \\
\midrule
Baseline & $1.0$ & $\approx 14$ & \rev{$43.7$} & \rev{$35.1$} & --- & --- \\
CoR~\cite{li2025chain} & $16$ & $\approx 224$ & $-1.6$ & $-21.6$ & +6.8 & +1.4 \\
\rev{Arrow-Guided}~\cite{omasa2025arrow} & $1.0$ & $\approx 14$ & $-5.2$ & +11.1 & +7.6 & +10.0 \\
\rev{EdgeCSC diagnostic (ours)} & $5.6$ & $\approx 78$ & \textbf{+25.9} & +25.1 & +3.2 & +6.2 \\
\bottomrule
\end{tabular}
}
\end{table}

\paragraph{Structural guidance and diagram complexity.}
\label{comperators}
Across Claude-4.6, GPT-5.5, and Gemini-3.5, \Agentic{} improves CW-F1 by $14.2$ pp on synthetic diagrams, rising to $26.1$ pp on large diagrams with more than 40 nodes (Table~\ref{tab:combined_comparators}). \rev{Absolute scores make the complexity trend explicit: Baseline $43.7{\to}57.9$ pooled and $35.1{\to}61.2$ on large diagrams. Appendix~\ref{app:triggering} further reports size-band Baseline scores of $31.1$/$40.2$/$39.4$ on small/medium/large diagrams in the router evaluation pool.} Its win rate increases from $57\%$ on small diagrams to $72\%$ on large ones. Thus, structural guidance does not produce a uniform improvement; its benefit increases with diagram complexity. The comparison methods provide additional context. CoR and Arrow-Guided do not improve pooled synthetic performance over Baseline ($-1.6$ and $-5.2$ pp, respectively), although Arrow-Guided gains $11.1$ pp on large diagrams. These results suggest that additional inference or visual guidance alone does not reproduce the benefits of an explicit graph-structured prior. EdgeCSC achieves a larger pooled synthetic gain ($25.9$ pp), but follows a different protocol averaging $5.6$ VLM calls. Thus, we use it as a diagnostic comparison rather than a directly comparable deployment strategy. Under the secondary triplet-based protocol (Appendix \ref{app:full_results}), SeeTheFlow also improves mean Macro F1 over Baseline on synthetic diagrams, from 0.472 to 0.554 pooled across models (0.326→0.439 on Large diagrams).

\paragraph{Adaptive routing and inference cost.}
\label{sec:cost}

Structural prior extraction takes less than 3 seconds on CPU, while an additional VLM call accounts for most of the intervention cost. The router thus aims to invoke structural guidance where its expected benefit justifies that cost. Using features extracted by CV/OCR, it routes only $4\%$ of small diagrams and $10\%$ of medium diagrams, compared with $79\%$ of large diagrams (Figure~\ref{fig:priorvlm_tradeoff}). These decisions use estimated structural properties rather than ground-truth diagram information. On large synthetic diagrams, \AlwaysOn{} improves CW-F1 by $27.9$ pp, compared with $26.1$ pp for \Agentic{}. \rev{The routed framework approaches the large-diagram benefit of always-on intervention while averaging $1.33$ router-only VLM calls pooled ($1.04$/$1.10$/$1.79$ on small/medium/large), rather than applying the additional call to every input. We report the pooled and large-diagram call averages separately, and treat optional refinement as an add-on rather than part of the default router-only cost.} It also limits unnecessary intervention on smaller diagrams, where the image-only prediction may already be correct. By limiting intervention on diagrams unlikely to benefit, the router reduces unnecessary VLM calls and their associated computational cost.

\begin{wraptable}{r}{0.6\textwidth}
\vspace{-10pt}
\centering
\small
\caption{Baseline and \Agentic{} CW-F1 across models, pooled over scored datasets. Bold values indicate the highest CW-F1 score and largest gain ($\Delta$). Win rate excludes ties; Gemma has a near-floor baseline.}
\label{tab:comparators}
\begin{tabular}{lrrrr}
\toprule
\textbf{Backbone} & \textbf{Baseline} & \textbf{\Agentic{}} & \textbf{$\Delta$ (pp)} & \textbf{Win \%} \\
\midrule
Claude-4.6   & 64.3 & 67.8 & +3.5 & 34 \\
GPT-5.5      & 65.4 & \textbf{70.3} & +4.9 & 49 \\
Gemini-3.5   & 39.9 & 62.7 & +22.8 & 71 \\
Gemma-3      & 1.3  & 27.9 & \textbf{+26.7} & 91 \\
Llama-4      & 26.2 & 12.2 & $-14.0$ & 27 \\
Qwen-3.5     & 37.1 & 29.2 & $-7.8$ & 15 \\
\bottomrule
\end{tabular}
\end{wraptable}

\paragraph{Variation across VLMs.}
\label{sec:backbone}
The benefit of structural guidance also depends on the VLM receiving the prior (Table~\ref{tab:comparators}): Claude and GPT-5.5 improve modestly ($3.5$ and $4.9$ pp), Gemini and Gemma show larger gains ($22.8$ and $26.7$ pp, though Gemma starts near-floor at $1.3$ CW-F1), while Llama-4 and Qwen-3.5 regress ($14.0$ and $7.8$ pp). \rev{Matched log diagnostics suggest that output-format and
instruction-following failures contribute substantially
to these regressions. For Llama-4 ($26.2{\to}12.2$), $80\%$ of outputs contain multiple Mermaid fences, $68\%$ contain conversational prose, predicted graphs average only $23.5$ nodes versus ${\approx}41$ prior nodes, and only $1.3\%$ of prior edges are reproduced. For Qwen-3.5 ($37.1{\to}29.2$), $58.8\%$ of Mermaid outputs are empty, parse success is ${\approx}50\%$, and only $2.2\%$ of prior edges are reproduced. In contrast, Gemma-3 improves from a near-floor matched Baseline
of $2.5$ to $31.7$ CW-F1 and reproduces $58.5\%$ of prior edges,
indicating substantial use of the scaffold. The benefit of structural
guidance depends on the receiving VLM's ability to use the supplied
scaffold and produce valid Mermaid output. The frequent formatting
and instruction-following failures observed for Llama and Qwen
suggest that backbone-specific reliability should also inform
the decision to apply guidance. A practical safeguard is to disable
guidance for backbones that frequently fail to produce valid
Mermaid output under structural conditioning; incorporating this
reliability signal into the router remains future work.}

\paragraph{Transfer to real-world flowcharts.}
\label{sec:realworld}

On the pooled real-world datasets, \Agentic{} improves CW-F1 by $11.2$ pp overall and $11.6$ pp on large diagrams (Table~\ref{tab:combined_comparators}). On FlowSight dataset with verified ground truth, the improvement is smaller (from $54.0$ to $60.8$ CW-F1, $+6.7$ pp, 95\% CI $[-2.1,+17.8]$). The label-strict triplet variant shows the same pattern on FlowSight ($0.552\to0.608$, $+5.6$ pp), driven mainly by node coverage ($+6.8$ pp; Appendix~\ref{app:full_results}).

Prior reliability matters most on real-world diagrams: on the hard subset, an unrepaired prior reduces CW-F1 from $66.7$ to $59.1$, below baseline, while structural repair raises it to $67.0$, and a ground-truth oracle reaches $69.5$. This shows both the cost of inaccurate structural information and that repairing the prior recovers most of the loss, with the remaining gap suggesting room for better decisions about when to apply structural guidance.

\begin{figure}[t]
    \centering
    \includegraphics[width=0.9\linewidth]{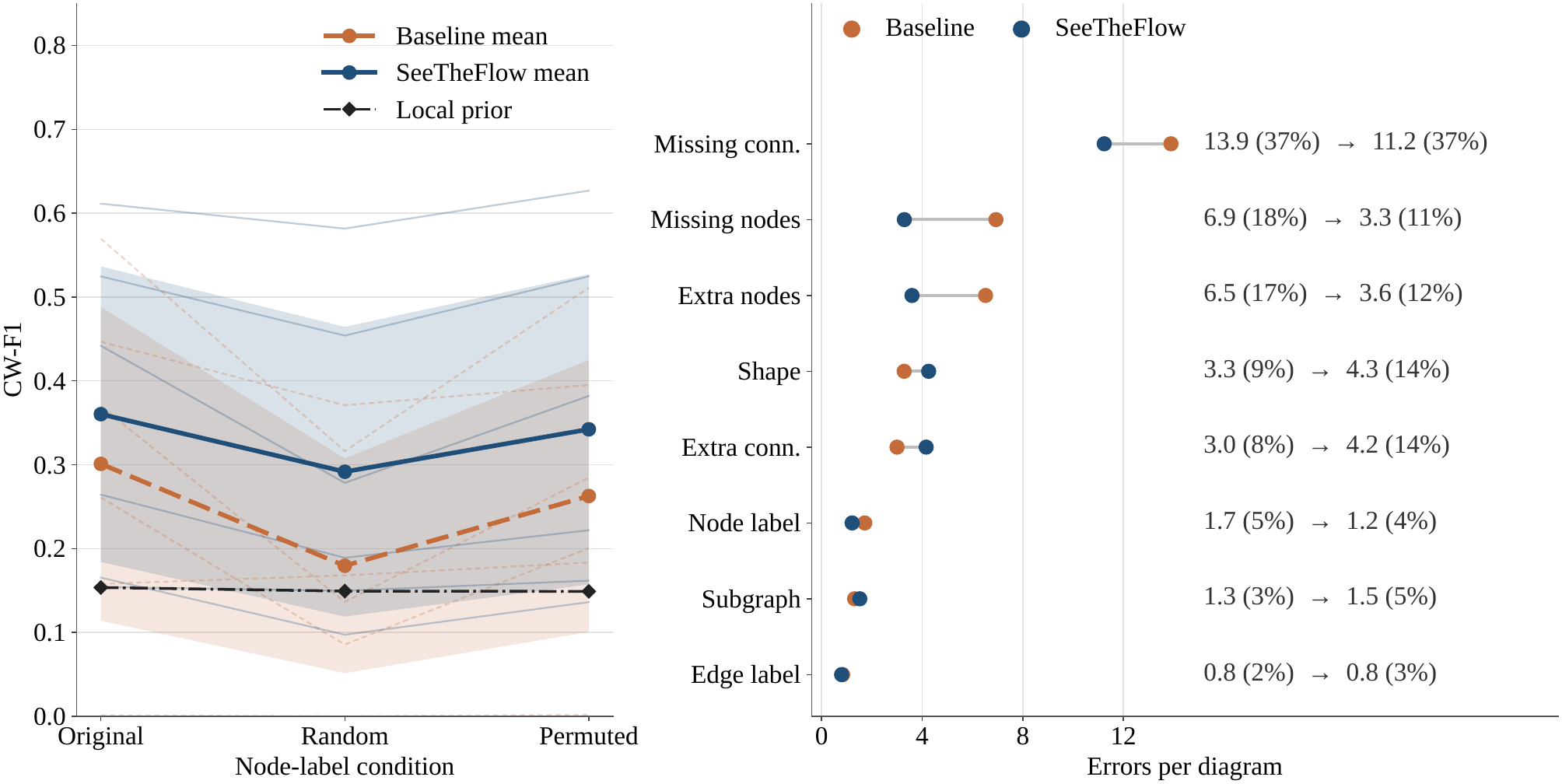}
    \caption{Left: CW-F1 under node-label perturbations. Baseline performance declines sharply, while \Agentic{} is comparatively stable. Right: Error distributions for Baseline and \Agentic{}. Structural guidance reduces missing nodes and connections but increases spurious connections.}
    \label{fig:error}
\vspace{-10pt}
\end{figure}

\paragraph{Sensitivity to node labels.}
\label{sec:robustness}
\rev{An alternative explanation for the observed gains is that image-only VLMs rely on semantic domain priors---guessing plausible connections from node-label text---rather than from visual layout.} To examine this possibility, we randomize or permute node labels while preserving the diagram layout. Under these perturbations, image-only CW-F1 decreases by $44.4$ pp for GPT-5.5 and $31.6$ pp for Claude, whereas \Agentic{} is comparatively stable. The extracted visual prior also changes little ($20.2$ to $18.8$), consistent with its reliance on visual layout and connectivity. The same pattern appears on FlowGen and a random split of Flowchart2Mermaid. For example, Claude's image-only CW-F1 falls to $0.006$ under label perturbation, while structure-conditioned inference remains comparatively robust (Figure~\ref{fig:error}, Appendix~\ref{app:full_results}). \rev{These results show that Baseline performance is sensitive to
label randomization; they do not isolate the contribution of
recovered connectivity from that of the OCR/node scaffold used
in CW-F1 node matching. A controlled edge-removal ablation that
holds CV node boxes and OCR labels fixed while toggling only
recovered edges is reported in Section~\ref{sec:ablations}.
On that slice, most of the gain comes from the node/OCR scaffold,
while recovered edges yield a mean increment of $2.1$\,pp
(95\% CI $[-0.7,+5.4]$).}

\textbf{Structural error analysis.}
\rev{Figure~\ref{fig:error} reports errors per diagram and each category's share of the eight plotted error categories. Total errors decrease from $37.4$ to $30.1$ per diagram ($-19.5\%$). Missing connections decrease from $13.9$ to $11.2$ ($-19.4\%$), so their share remains approximately $37\%$ because the numerator and total decline at nearly the same rate; spurious connections rise from about $8\%$ to $14\%$ of plotted errors. On hard diagrams, connection F1 increases from $0.32$ to $0.48$.} These results indicate that structural guidance primarily reduces omissions in the recovered graph, but can also introduce connections absent from the source diagram. Its benefit depends on the balance between missing and spurious structure, the reliability of the extracted prior, and the VLM's ability to use that prior appropriately. Adaptive routing addresses the first consideration by selecting diagrams likely to benefit from intervention; improving prior reliability and model-specific use of structural guidance remain directions for future work (Section~\ref{conclusion}).

%% file: Sections/ablation-ed.tex
\begin{wrapfigure}{t}{0.55\textwidth}
\centering
\vspace{20pt}
\includegraphics[width=\linewidth]{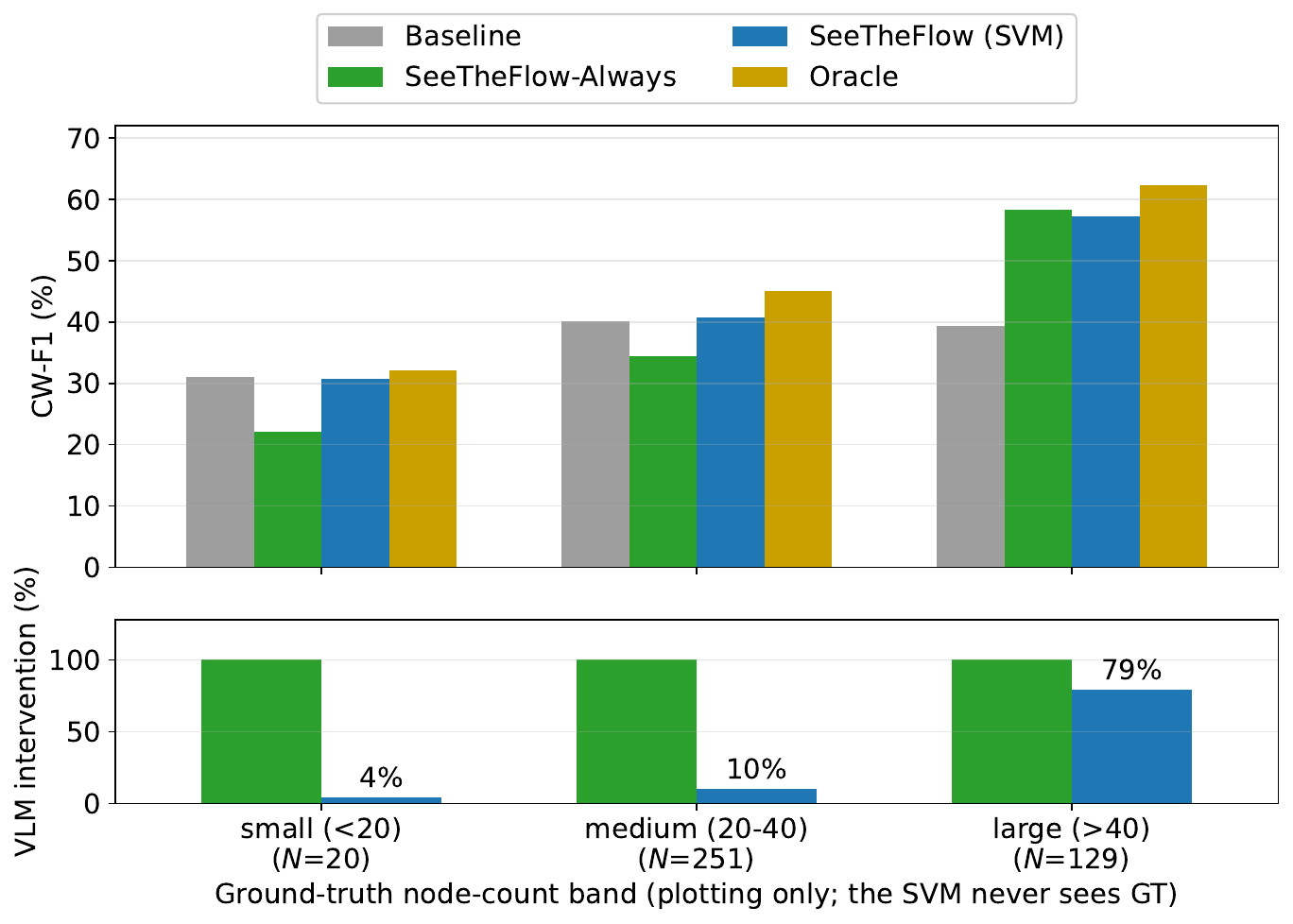}
\caption{Routing by diagram size. \AlwaysOn{} scores $58.3$ on large diagrams but $22.1$ on small ones (Baseline: $31.1$). The SVM invokes structural guidance on $4\%$, $10\%$, and $79\%$ of small, medium, and large diagrams, respectively.}
\label{fig:priorvlm_tradeoff}
\vspace{-5pt}
\end{wrapfigure}

\section{Ablation Studies}
\label{sec:ablations}

The previous section established a tradeoff: structural guidance recovers topology missed by image-only decoding, but an unreliable prior can introduce errors. We examine three questions: how much of the gain comes from the prior rather than additional inference, how prior unreliability affects performance, and if selective routing can retain the benefits without intervening on every diagram.

\textbf{Does the structural prior drive the gain?}
On large synthetic diagrams (Appendix~\ref{app:component_xmodel}), \AlwaysOn{} raises CW-F1 from $49.6$ to $81.1$ ($+31.5$ pp) over Baseline. This is our primary evidence that exposing an explicit structural prior recovers topology that image-only decoding misses.

\rev{\textbf{Contributions of node and edge information.}
We evaluate the components of the structural prior on 25 large
synthetic diagrams without subgraphs (more than 40 ground-truth
nodes), using Claude-4.6. Keeping CV node boxes and OCR labels
identical across conditions, we compare guidance with and without
recovered edges. CW-F1 increases from 49.0 for image-only inference
to 76.2 with the OCR/node scaffold and 78.2 with the full prior.
The scaffold thus provides most of the improvement on this subset.
Recovered edges contribute a smaller mean increment of 2.1 pp
(95\% paired bootstrap CI $[-0.7,+5.4]$), with their effect varying
across diagrams: 12 improve, 12 decline, and one is unchanged.}

\textbf{Structural guidance and image-only refinement.}
We compare external structural guidance with an additional
image-only refinement call. SeeTheFlow-ImageCritique receives
the image and its previous Mermaid prediction, without the
CV/OCR-derived prior. On the matched synthetic split, it
reaches 83.4 CW-F1, compared with 81.1 for SeeTheFlow-Always
and 82.0 for Prior+Fix. Thus, both structural conditioning
and iterative visual refinement substantially improve recovery
on these clean synthetic diagrams. On the hard real-world
subset, ImageCritique remains at the image-only baseline
of 66.7, while prior-based performance varies from 59.1
with the unrepaired prior to 67.0 with the repaired scaffold.
This variation highlights the importance of prior reliability
when applying structural guidance to real-world images.

\textbf{Does symbolic verification drive the gain?}
Adding symbolic refinement on top of \AlwaysOn{} increases CW-F1 only to $82.0$ (Appendix~\ref{app:prior_params}), a further $+0.8$ pp. The verifier contributes marginally in this controlled setting; The gain mostly comes from the structural prior itself, with adaptive routing using fewer VLM calls (\rev{$1.33$ router-only} versus \Iterate{}'s $2.0$).

\textbf{Prior unreliability can reduce performance; repair recovers part of the loss.}
On the hard real-world subset, an unrepaired prior reduces CW-F1 from $66.7$ to $59.1$, below the image-only Baseline. Deterministic repair raises the score to $64.7$, while the conservative scaffold policy, which backs off toward Baseline when repair confidence is low, raises it further to $67.0$. A reliability oracle that selects the better of Baseline and prior-based inference for each diagram using ground-truth outcomes reaches $69.5$. These results show both the cost of an inaccurate prior and the benefit of limiting it. The remaining $2.5$-point gap between the scaffold and the oracle suggests that more accurate prior-quality estimates may improve the decision to use structural guidance.

\textbf{Selective routing retains much of the benefit while reducing intervention.}
Because structural guidance can help complex diagrams but hurt simple or noisy ones, applying it unconditionally is not always beneficial. Figure~\ref{fig:priorvlm_tradeoff} shows that \AlwaysOn{} scores $58.3$ on large diagrams but falls below Baseline on small ones ($22.1$ versus $31.1$). Using inexpensive CV/OCR features, the linear SVM router invokes structural guidance on $4\%$ of small, $10\%$ of medium, and $79\%$ of large diagrams, without access to ground truth. On the held-out evaluation, routing achieves $44.7$ CW-F1 while intervening on roughly one-third of diagrams and averaging \rev{$1.33$ router-only} VLM calls per diagram, compared with $40.2$ CW-F1 for unconditional intervention and $48.8$ for a routing oracle that selects the better strategy per diagram using ground-truth outcomes. The gap to the routing oracle provides further evidence that intervention decisions can be improved beyond prior-quality estimation alone. Since extracted graph size also correlates with OCR density and node count, these results do not isolate topological difficulty as the source of the router's predictive power; they show that inexpensive features help identify diagrams that benefit from structural guidance.

\rev{\textbf{Routing with size and structural features.}
We compare the learned SVM router with a simple size threshold
under the same out-of-fold protocol. The size threshold achieves
$44.3$ CW-F1 at $34.5\%$ intervention, while the SVM achieves
$44.7$ at approximately $33\%$. Both improve over image-only
inference ($39.3$) and unconditional structural guidance ($40.2$).
Their performance is also similar across size bands: the threshold
scores $31.1$/$40.3$/$57.6$ CW-F1 on small/medium/large diagrams,
compared with $30.8$/$40.8$/$57.2$ for the SVM. Thus, diagram size
 provides a useful routing signal, with the SVM achieving
slightly higher pooled accuracy at a lower intervention rate.
The oracle score of $48.8$ indicates further room to improve
intervention selection.}

%% file: Sections/appendix.tex
% -----------------------------------------------------------------------
% Appendix — SeeTheFlow (ICLR 2026)
% -----------------------------------------------------------------------
% \appendix is declared in the main file before \input{appendix}.

\section{Prompts}
\label{app:prompts}

We provide the full prompts used in each stage of the SeeTheFlow pipeline. All prompts are
fixed across models and datasets; no model-specific tuning was performed. The canonical
model names used throughout this appendix and the main paper are Claude-4.6, GPT-5.5,
Gemini-3.5, Gemma-3-27B, Llama-4, and Qwen-3.5; legacy pilot runs with older names are
not part of the canonical evaluation set.

\subsection{Baseline Prompt}
\label{app:prompts:baseline}

The baseline prompt is given to the VLM with only the flowchart image as input. It instructs
the model to generate a valid Mermaid representation from the image alone, without any
structural prior or feedback.

\begin{small}
\begin{verbatim}
You are an expert Mermaid flowchart code generator.
You will receive a flowchart image.

Your job: Look at the image carefully and generate valid Mermaid
flowchart code.

Rules:
- Start with: flowchart TD
- Node shapes:
  * oval/start/end          --> node([label])
  * diamond/decision        --> node{label}
  * rectangle/process       --> node[label]
  * parallelogram/io        --> node[/label/]
  * terminals with no text  --> node(())
  * cylinders/databases     --> node[(label)]
  * subgraphs: subgraph name ... end
- Edges with labels: --> |label|
- Node IDs: use simple n1, n2, n3...
- Generate ONLY the Mermaid code, nothing else, no markdown fences

Example output:
flowchart TD
    n1([Start])
    n1 --> n2[Validate Input]
    n2 --> n3{Valid?}
    n3 --> |Yes| n4[Process Data]
    n3 --> |No| n2
    n4 --> n5([End])
\end{verbatim}
\end{small}

\subsection{Agentic Pass 1: Structure-Conditioned Inference}
\label{app:prompts:pass1}

The first agentic pass conditions the VLM on both the flowchart image and the structural
prior extracted by the CV/OCR pipeline. The model is instructed to treat the image as the
primary source of truth and use the prior to recover elements it might otherwise miss.

\begin{small}
\begin{verbatim}
You are an expert Mermaid flowchart code generator.

You will receive:
1. A flowchart image — PRIMARY source of truth
2. Pre-extracted nodes/edges from OpenCV + EasyOCR (may contain errors)
3. Topology hints pre-computed from the CV graph — use these to
   recover missing edges

IMPORTANT — reading the pre-extracted data:
- Shape types may be misclassified. Pay special attention to
  PARALLELOGRAM HINT field.
- OCR text may be garbled — correct it from the image
- Edges may be missing; use topology hints to recover them
- ALWAYS treat the image as the intended source of truth
- The topology hints section lists likely sequential chains and
  spatial neighbors — these are strong evidence for missing edges

Shape rules:
  oval/start/end        --> node([label])
  diamond/decision      --> node{label}
  rectangle/process     --> node[label]
  parallelogram/io      --> node[/label/]  (slanted sides)
  terminals w/ no text  --> node(())
  cylinders/databases   --> node[(label)]
  subgraphs: subgraph name ... end

Edge rules:
  Decision diamonds MUST have at least 2 outgoing edges, labeled when the
  image shows yes/no (or equivalent) branch text; multi-way decisions are
  allowed when more than two outgoing arrows are clearly visible

Node IDs: use n1, n2, n3... (do not reuse IDs from extracted data)
Start with: flowchart TD
Output ONLY the Mermaid code, no markdown fences, no explanation.
\end{verbatim}
\end{small}

\subsection{Agentic Pass 2: Feedback Repair}
\label{app:prompts:repair}

The repair prompt is used in the iterative correction loop. The VLM receives the original
image, its previous prediction, and a structured violation report from the symbolic checker.
It is instructed to fix only the listed violations and leave the rest of the graph unchanged.

\begin{small}
\begin{verbatim}
You are a Mermaid flowchart code repair expert.

You will receive:
1. The flowchart image (PRIMARY truth)
2. Your previous Mermaid output
3. A structured violation report from a symbolic graph checker

Your job: fix ONLY the listed violations. Do not restructure the
entire diagram. For each violation, look at the image to confirm
it, then apply the fix.

Output the complete corrected Mermaid code only.
No markdown fences, no explanation.
\end{verbatim}
\end{small}

% -----------------------------------------------------------------------
\section{Dataset: Generation Details}
\label{app:dataset}

Our dataset was generated using GPT-5~\cite{singh2025openai} with a two-stage prompting
procedure. In the first stage, we prompted the model to produce a domain description and a
set of semantically meaningful node labels appropriate for that domain. In the second stage,
we prompted it to generate a flowchart structure — as a node list with types and an edge list
— satisfying explicit constraints on node count, connectivity, and control-flow patterns.
The generated structures were then rendered to images using a deterministic Mermaid layout
pipeline.

\paragraph{Difficulty levels.} Easy diagrams have at least 15 nodes and edges and follow
near-linear control flow with at most one branching point. Medium diagrams have at least 25
nodes and edges with moderate branching (2--4 decision nodes). Hard diagrams have at least
35 nodes and edges with dense connectivity and nested control flow including loops.

\paragraph{Subgraph conditions.} For each difficulty level, we generated both a no-subgraph
variant and a subgraph variant. In the subgraph variant, the prompt explicitly required 3--4
hierarchical subgraphs grouping semantically related nodes.

\paragraph{Domains.} The domains span a broad range including software deployment,
clinical decision-making, supply chain logistics, legal review, financial auditing, and
educational assessment, among others. Domain diversity was enforced by rejecting any
domain with cosine similarity above 0.85 to an existing domain embedding (using a
sentence-transformer model for embedding).

\paragraph{Reproducibility.} Because the dataset is procedurally generated, it can be
available to create additional instances beyond the fixed evaluation snapshot. Generation
scripts and prompts will be released with the code.

\subsection{Dataset Examples.} 
\begin{figure}[htbp]
    \centering
    % Change [b] to [t] to align the TOP edges
    \begin{subfigure}[t]{0.48\textwidth}
        \centering
        \includegraphics[width=0.48\textwidth]{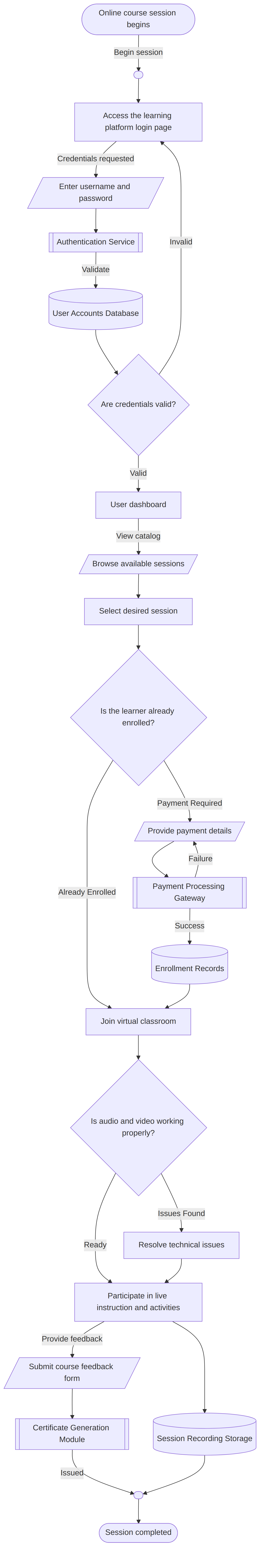}
        \caption{Standard sequential flow.}
        \label{fig:flowchart_simple}
    \end{subfigure}
    % Change [b] to [t] here as well
    \begin{subfigure}[t]{0.48\textwidth}
        \centering
        \includegraphics[width=\textwidth]{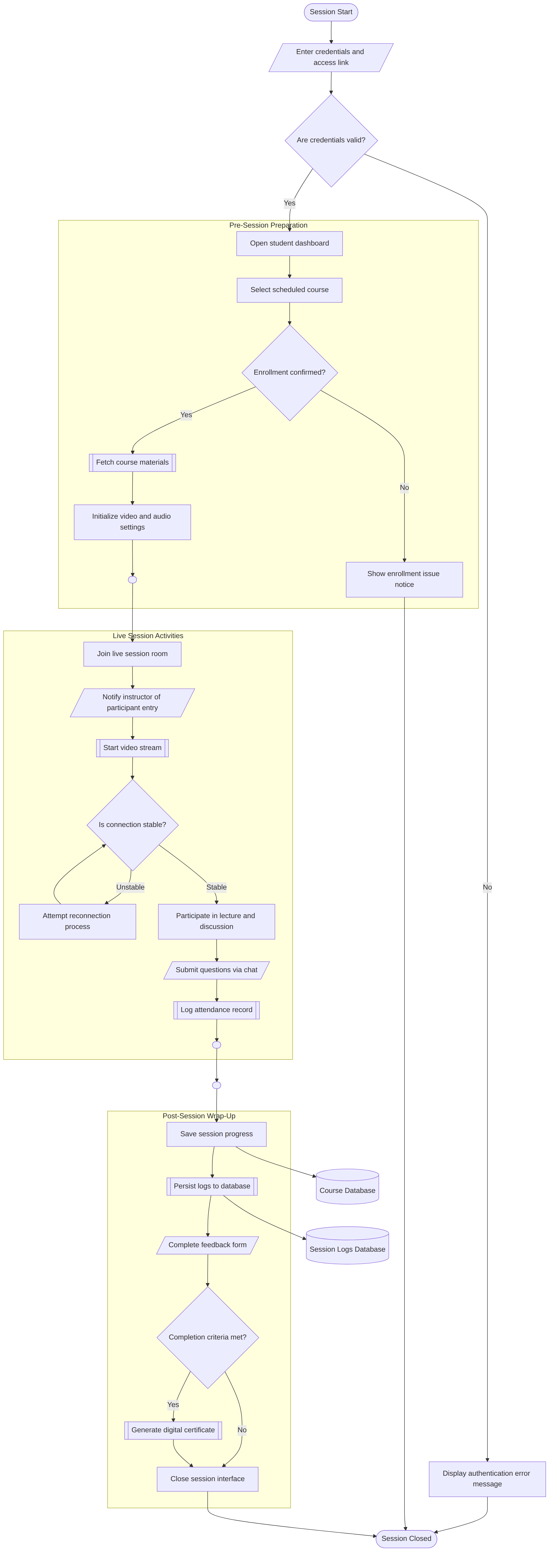}
        \caption{Enhanced subgraph flow.}
        \label{fig:flowchart_subgraphs}
    \end{subfigure}
    
    \caption{Comparison of generated flowchart structures.}
    \label{fig:gpt_mermaid_comparison}
\end{figure}

We present two example flowcharts generated by GPT and rendered using Mermaid to illustrate structural variability within the dataset. Figure~\ref{fig:flowchart_simple} shows a standard sequential representation organized as a single flat graph, while Figure~\ref{fig:flowchart_subgraphs} depicts the same online class session using multiple nested subgraphs. Although both examples belong to the same difficulty level (\textit{Easy}), their structural organization differs substantially. The subgraph-based version introduces hierarchical grouping and more explicit logical decomposition, resulting in a significantly different graph topology despite preserving the same underlying semantics. The two renders share a domain and differ in hierarchical structure, which is the controlled contrast used in Section~\ref{sec:dataset}.

\subsection{Dataset Diagnostics}

We provide additional statistics characterizing the structural and semantic properties of all evaluated datasets. These diagnostics quantify differences in graph topology, primitive composition, lexical diversity, and higher-order control-flow structure.

Unlike datasets that primarily vary in graph size, our benchmark exhibits substantial variation in structural organization across difficulty levels. In particular, harder diagrams contain more loops, nested branches, reconvergent paths, and hierarchical subgraphs, indicating that complexity increases correspond to genuine topological differences rather than simple node-count scaling.

We additionally analyze lexical diversity to evaluate potential template reuse across generated diagrams. Despite shared application domains, inter-diagram similarity remains low under both edit-distance and embedding-based similarity metrics, suggesting that the dataset does not collapse into repeated textual or structural patterns.

\begin{table}[t]
\centering
\small
\caption{Graph topology statistics pooled across all diagrams. \textbf{Nodes} is the corpus-wide total node count (not per diagram). In/Out Mean, Std, and Max are in-degree and out-degree statistics over that pooled node set.}
\label{tab:graph_stats}
\begin{tabular}{lcccccccc}
\toprule
Dataset & Nodes & In Mean & In Std & In Max & Out Mean & Out Std & Out Max \\
\midrule
Flow2Mermaid & 37,355 & 1.091 & 0.541 & 12 & 1.091 & 0.521 & 9 \\
FlowGen & 17,958 & 1.367 & 0.800 & 6 & 1.367 & 0.789 & 6 \\
SeeTheFlow & 41,798 & 1.148 & 0.532 & 9 & 1.148 & 0.524 & 7 \\
\bottomrule
\end{tabular}
\end{table}

\begin{table}[t]
\centering
\small
\caption{Distribution of flowchart primitives across datasets. Values denote fraction of nodes unless otherwise specified.}
\label{tab:primitive_stats}
\begin{tabular}{lccccc}
\toprule
Dataset & Rectangle & Decision & Terminal & Cylinder & Subgraphs/Diagram \\
\midrule
Flow2Mermaid & 73.4\% & 16.2\% & 10.4\% & 0.0\% & 0.00 \\
FlowGen & 50.7\% & 8.2\% & 32.6\% & 8.5\% & 1.00 \\
SeeTheFlow & 65.7\% & 16.6\% & 10.5\% & 7.2\% & 1.59 \\
\bottomrule
\end{tabular}
\end{table}

\begin{table}[t]
\centering
\small
\caption{Lexical diversity statistics across datasets. Lower similarity values indicate greater semantic diversity.}
\label{tab:lexical_diversity}
\begin{tabular}{lcccc}
\toprule
Dataset & Unique Labels & TTR & Lev. Similarity $\downarrow$ & SBERT Similarity $\downarrow$ \\
\midrule
Flow2Mermaid & 27,903 & 0.2030 & 0.1782 & 0.0787 \\
FlowGen & 4,341 & 0.0727 & 0.2078 & 0.0987 \\
SeeTheFlow & 30,610 & 0.0461 & 0.2031 & 0.0813 \\
\bottomrule
\end{tabular}
\end{table}

\begin{table}[t]
\centering
\small
\caption{Average higher-order structural motifs per diagram.}
\label{tab:motif_stats}
\begin{tabular}{lccccc}
\toprule
Dataset & Loops & Branches & Nested Branches & Reconvergence & Isolated Subgraphs \\
\midrule
Flow2Mermaid & 0.924 & 3.972 & 7.794 & 2.678 & 0.165 \\
FlowGen & 1.674 & 5.116 & 14.935 & 5.015 & 0.000 \\
SeeTheFlow & 3.848 & 7.160 & 25.636 & 5.463 & 0.212 \\
\bottomrule
\end{tabular}
\end{table}

Overall, these statistics show that the proposed benchmark differs substantially from prior datasets in both structural and semantic composition. In particular, the increase in loops, branching patterns, nested control-flow structures, and hierarchical organization demonstrates that higher-complexity splits are not generated through simple template scaling. Instead, the dataset exhibits meaningful topological variation across difficulty levels while maintaining low inter-diagram semantic similarity.

% -----------------------------------------------------------------------
\subsection{Graph construction Examples}
\label{app:qualitative}

\paragraph{Edge and direction heuristics (reimplementation).}
After node contours are found and node interiors are masked out of the binarized ink map, directed edges are recovered by three deterministic OpenCV paths implemented in \texttt{Agentic-CV/agents/cv\_extractor.py}: (i)~contour-diameter endpoints on remaining ink; (ii)~morphological skeleton endpoints snapped to nearest node boxes; (iii)~probabilistic Hough segments (\texttt{HoughLinesP}) as a fallback. Each candidate segment is assigned endpoints to the nearest nodes within a size-scaled radius. Direction uses a local ink-density arrowhead proxy at the two ends, with a top-down spatial bias when density is ambiguous (prefer higher$\to$lower). Pairing then applies the node/OCR repairs listed in Section~\ref{sec:pairing}.

\paragraph{Sanitization regimes (light / scaffold / full / image-only).}
The backbone-agnostic policy in Section~\ref{sec:method} is \texttt{sanitize\_prior} (\texttt{Agentic-CV/agents/prior\_quality.py}). It never uses ground-truth graphs. After OCR hygiene, ghost-drop, and $E/N$ edge-budgeting:
\begin{itemize}[leftmargin=1.5em, noitemsep, topsep=2pt]
  \item \textbf{full:} labeled nodes and CV edges are shown; the symbolic loop of Section~\ref{sec:method} is allowed.
  \item \textbf{scaffold:} keep labels and optional layer titles, \emph{drop all CV edges} (under/over-dense $E/N$, hierarchy-mesh risk, or OCR-geometry noise).
  \item \textbf{light:} small estimated size: a capped label inventory and no edges; no symbolic fix.
  \item \textbf{image-only} (\texttt{skip\_prior}): perception collapse, garbage/short-token OCR soup, or hierarchical overdense skip --- the VLM sees the image with an explicit ignore-prior hint.
\end{itemize}
Priority is skip $>$ light $>$ scaffold $>$ full. This is the same four-way choice named in Figure~\ref{fig:pipeline}.

\begin{figure}[t]
    \centering
    \begin{subfigure}[t]{0.34\textwidth}
        \centering
        \includegraphics[width=0.48\textwidth]{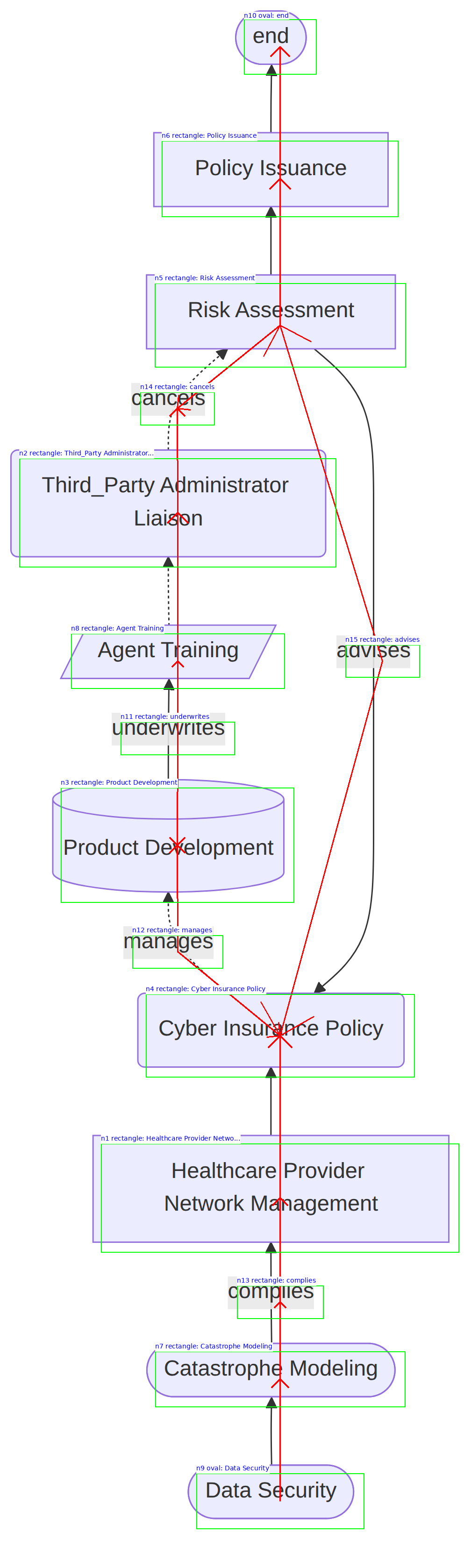}
        \caption{Refined graph after heuristic corrections and text pairing.}
        \label{fig:qual_refined_graph}
    \end{subfigure}
    \begin{subfigure}[t]{0.65\textwidth}
        \centering
        \includegraphics[width=\textwidth]{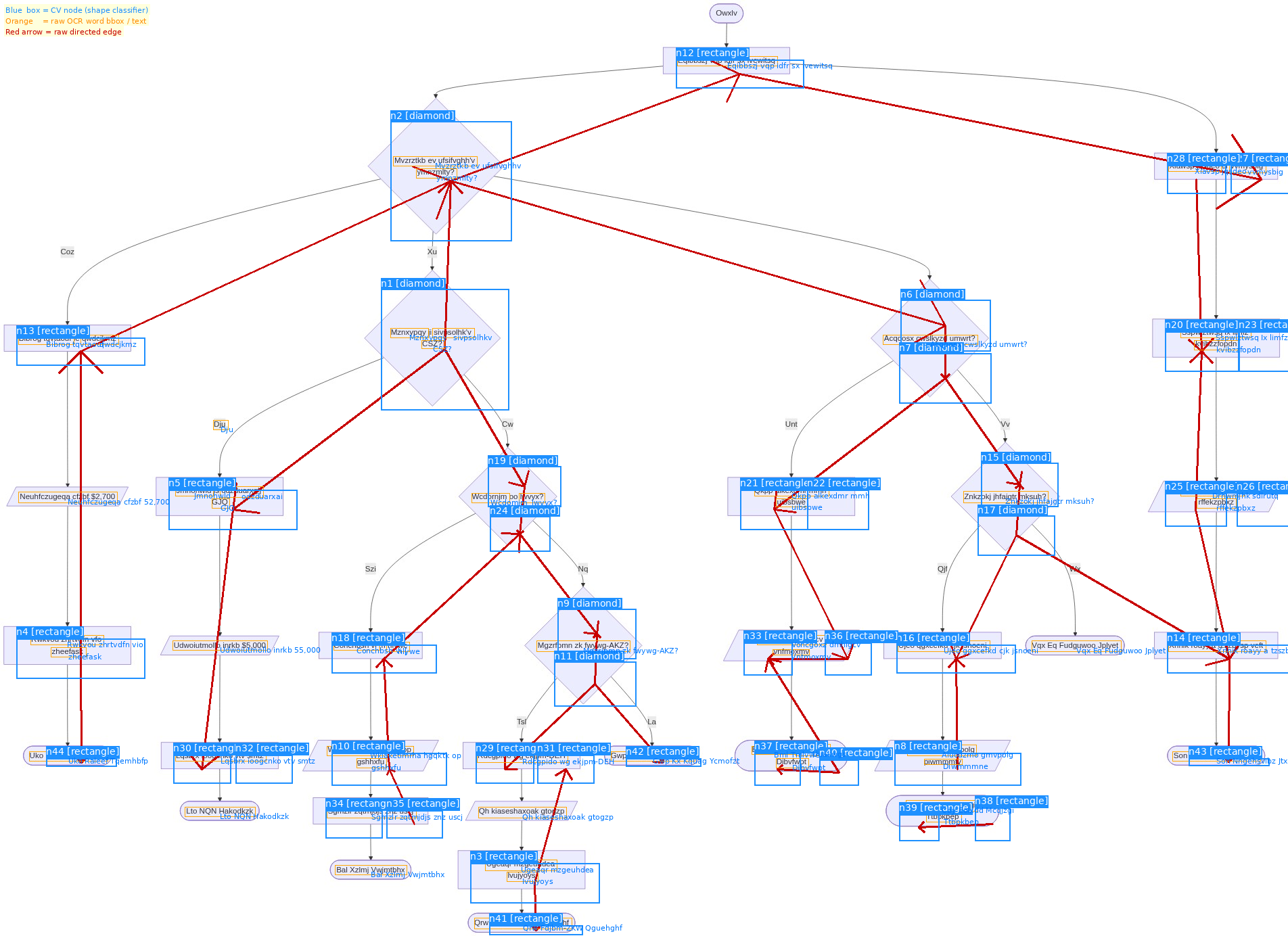}
        \caption{Intermediate extraction before heuristic refinement.}
        \label{fig:qual_intermediate_graph}
    \end{subfigure}
    
    \caption{Qualitative examples of the proposed local graph-construction pipeline.}
    \label{fig:qual}
\end{figure}

Figure~\ref{fig:qual} presents two qualitative examples of our local graph-construction pipeline applied to flowchart images. Figure~\ref{fig:qual}b shows the intermediate output prior to applying heuristic refinements and text-shape pairing. Even on a structurally complex flowchart, the pipeline successfully extracts most nodes and edges; however, several common errors remain visible, including duplicated text detections for a single node, text regions incorrectly classified as shapes, and missing edge connections. These issues are partially corrected through our heuristic post-processing stage.

Figure~\ref{fig:qual}a shows the final refined graph after text pairing and heuristic correction. The resulting structure is substantially cleaner and more coherent, demonstrating the effectiveness of the refinement stage. Nevertheless, some residual errors still persist, such as incorrect edge associations caused by edge-label ambiguity and occasional shape misclassification (e.g., predicting a rectangle instead of a cylinder). These examples highlight both the robustness of the proposed pipeline and the remaining challenges in flowchart understanding under visually complex layouts.

\subsection{Hard Subset of the Real-World Data}
\label{app:rwh}

The real-world release is carved from FlowSight~\cite{flowsight2025}, FC-Detection~\cite{fcdetection2025},
and FlowCE~\cite{zhang2024flowce}, as described in Section~\ref{sec:dataset}.

\paragraph{Primary vs.\ diagnostic.} Automatic CW-F1 uses FlowSight author Mermaid only
(Section~\ref{sec:dataset} and Appendix~\ref{app:real_combined}). FC-Detection and FlowCE
are released for inspection and are not included in any pooled CW-F1 number, including
the real-world columns of Table~\ref{tab:combined_comparators}. The commercial averages
in that table use Claude-4.6, GPT-5.5, and Gemini-3.5. Router call accounting for the
same policy is in Appendix~\ref{app:triggering}.

% -----------------------------------------------------------------------
\section{Full Results: Macro F1 by Model and Dataset}
\label{app:full_results}

This section presents the comprehensive experimental results across all benchmark datasets, backbone architectures, and baseline comparisons. Due to space constraints in the main text, only aggregate summaries were reported; here, we expand on those findings by detailing the full Macro-F1 performance along with fine-grained triplet-level metrics (Precision, Recall, and F1). These granular results provide deeper insight into how each approach performs across varying levels of diagrammatic and relational complexity.

\paragraph{Triplet-Based Evaluation (secondary)}
Following the FlowGen~\cite{flowgen} setting, each flowchart can be represented as a set of triplets encoding labeled edges $(A, X, B)$, connectivity $(A, \texttt{connectedTo}, B)$, and subgraph membership $(A, \texttt{partOf}, B)$. We report \textit{Strict F1} (exact string match) and \textit{Relaxed F1 (rF1)}, which uses normalized edit similarity:

\begin{equation}
    \text{ES}(S_1, S_2) = 1 - \frac{\text{EditDistance}(S_1, S_2)}{\max(|S_1|, |S_2|)}
\end{equation}

A predicted triplet $(h_p, r_p, t_p)$ matches a gold triplet $(h_g, r_g, t_g)$ if $\min\{\text{ES}(h_p,h_g), \text{ES}(r_p,r_g), \text{ES}(t_p,t_g)\} > 0.85$.

% -----------------------------------------------------------------------
\subsection{Chain-of-Region Baseline Comparison}
\label{app:cor}
\label{app:cor_protocol}

As discussed in Section~\ref{sec:results}, Chain-of-Region (CoR)~\cite{li2025chain} is the closest
training-free, inference-time comparator we reimplement. Table~\ref{tab:combined_comparators}
charges CoR the \emph{published default} of 16 VLM calls ($\approx 224$\,s). Our OpenRouter
runner (\texttt{Codes/iclr/run\_cor\_openrouter.py}) follows the same region-inventory then
global-synthesis protocol: the VLM enumerates nodes/edges from the image, optionally refines
that inventory, then emits Mermaid. There is no external region detector and no fixed $K$-tile
grid, matching the SeeTheFlow OpenRouter setting. We do not claim this is a pixel-perfect copy
of every original CoR hyperparameter; it is the training-free multi-pass protocol used for the
Table~\ref{tab:combined_comparators} CoR cells.

\paragraph{Historical GPT-5.5 macro-F1 matrix.}
For completeness, Table~\ref{tab:cor} retains an earlier GPT-5.5 CoR vs.\ \Agentic{} comparison under
legacy triplet-style macro F1 / connection F1 / entity F1 (not CW-F1). Main-paper CoR $\Delta$
cells use CW-F1 as in Section~\ref{sec:results}. These appendix tables are \emph{not} mixed into
the commercial CW-F1 averages.

On the hard synthetic splits in Table~\ref{tab:cor}, \Agentic{} is the stronger method
(SeeTheFlow Hard $0.623$ vs.\ $0.452$ Macro F1; Hard-NoSub $0.552$ vs.\ $0.108$).
That is the same complexity pattern as the CW-F1 results in Section~\ref{sec:results}:
the structural prior helps where image-only decoding loses long-range connections.
Table~\ref{tab:combined_comparators} is the CW-F1 comparison and charges CoR its published
16-call budget.

\begin{table}[t]
\centering
\caption{Legacy triplet Macro F1, connection F1, and entity F1 for CoR vs.\ \Agentic{} (GPT-5.5). These are \emph{not} CW-F1. Bold indicates the better result per metric per split.}
\label{tab:cor}
\small
\setlength{\tabcolsep}{5pt}
\begin{tabular}{llcccccc}
\toprule
& & \multicolumn{3}{c}{CoR} & \multicolumn{3}{c}{SeeTheFlow} \\
\cmidrule(lr){3-5}\cmidrule(lr){6-8}
Dataset & Split & Macro F1 & Conn. F1 & Entity F1 & Macro F1 & Conn. F1 & Entity F1 \\
\midrule
Flow2Merm & Hard         & 0.945 & 0.904 & 0.971 & \textbf{0.945} & \textbf{0.930} & \textbf{0.986} \\
Flow2Merm & Random       & 0.489 & 0.417 & 0.565 & \textbf{0.694} & \textbf{0.703} & \textbf{0.898} \\
Flow2Merm & Permuted     & \textbf{0.944} & \textbf{0.932} & \textbf{0.982} & 0.807 & 0.826 & 0.973 \\
\midrule
FlowGen   & Easy         & \textbf{0.834} & \textbf{0.833} & \textbf{0.998} & 0.715 & 0.789 & 0.990 \\
FlowGen   & Easy-Rand    & 0.657 & 0.712 & 0.993 & \textbf{0.669} & \textbf{0.822} & 0.983 \\
FlowGen   & Hard         & \textbf{0.488} & \textbf{0.385} & \textbf{0.856} & 0.403 & 0.310 & 0.800 \\
FlowGen   & Hard-Rand    & \textbf{0.330} & \textbf{0.268} & \textbf{0.711} & 0.256 & 0.206 & 0.655 \\
FlowGen   & Hard-Perm    & \textbf{0.435} & \textbf{0.335} & \textbf{0.855} & 0.351 & 0.265 & 0.795 \\
\midrule
SeeTheFlow & Easy        & \textbf{0.914} & \textbf{0.861} & \textbf{0.965} & 0.834 & 0.790 & 0.961 \\
SeeTheFlow & Medium      & 0.800 & 0.744 & 0.898 & \textbf{0.842} & \textbf{0.792} & \textbf{0.957} \\
SeeTheFlow & Hard        & 0.452 & 0.322 & 0.525 & \textbf{0.623} & \textbf{0.518} & \textbf{0.828} \\
SeeTheFlow & Easy-NoSub  & \textbf{0.915} & \textbf{0.866} & \textbf{0.964} & 0.815 & 0.765 & 0.956 \\
SeeTheFlow & Medium-NoSub& 0.716 & 0.614 & 0.807 & \textbf{0.849} & \textbf{0.813} & \textbf{0.955} \\
SeeTheFlow & Hard-NoSub  & 0.108 & 0.047 & 0.163 & \textbf{0.552} & \textbf{0.416} & \textbf{0.749} \\
\bottomrule
\end{tabular}
\end{table}

Tables~\ref{tab:full_claude}--\ref{tab:full_qwen} report split-level \emph{legacy triplet Macro F1}
(not CW-F1) for all six evaluated models, including the Local prior baseline. Section~\ref{sec:results}
uses CW-F1; these tables exist only for continuity with earlier triplet scoring. The Local column
is the CV/OCR graph with no VLM. Repair-step leave-one-outs appear in Appendix~\ref{app:prior_params}.

These tables use the legacy triplet Macro F1, not CW-F1. On the hard split of our benchmark,
\Agentic{} improves over Baseline for Claude-4.6 ($0.500\rightarrow0.778$), GPT-5.5
($0.212\rightarrow0.467$), and Gemma-3-27B ($0.000\rightarrow0.203$), consistent with the
CW-F1 gains on large diagrams in Section~\ref{sec:results}. The router in
Section~\ref{sec:adaptive} is what keeps that extra call off diagrams the image-only
baseline already parses well.

\begin{table}[t]
\centering
\caption{Legacy triplet Macro F1 — Claude-4.6. Baseline, Local prior, and \Agentic{}. Not CW-F1.}
\label{tab:full_claude}
\small
\begin{tabular}{llrrr}
\toprule
Dataset & Split & Baseline & Local & \Agentic{} \\
\midrule
SeeTheFlow & Easy              & 0.839 & 0.422 & 0.806 \\
SeeTheFlow & Medium            & 0.847 & 0.425 & 0.811 \\
SeeTheFlow & Hard              & 0.500 & 0.232 & \textbf{0.778} \\
Flow2Merm  & Standard          & 0.822 & 0.361 & 0.829 \\
Flow2Merm  & Hard              & 0.630 & 0.324 & \textbf{0.853} \\
Flow2Merm  & Random            & 0.008 & 0.308 & \textbf{0.489} \\
FlowGen    & Easy              & 0.750 & 0.312 & 0.568 \\
FlowGen    & Hard              & 0.403 & 0.130 & 0.343 \\
FlowGen    & Random (easy+hard)& 0.364 & 0.214 & 0.309 \\
\bottomrule
\end{tabular}
\end{table}

\begin{table}[t]
\centering
\caption{Legacy triplet Macro F1 — GPT-5.5. Not CW-F1.}
\label{tab:full_gpt}
\small
\begin{tabular}{llrrr}
\toprule
Dataset & Split & Baseline & Local & \Agentic{} \\
\midrule
SeeTheFlow & Easy              & 0.809 & 0.422 & 0.762 \\
SeeTheFlow & Medium            & 0.626 & 0.425 & \textbf{0.760} \\
SeeTheFlow & Hard              & 0.212 & 0.232 & \textbf{0.467} \\
Flow2Merm  & Standard          & 0.785 & 0.361 & \textbf{0.821} \\
Flow2Merm  & Hard              & 0.778 & 0.324 & \textbf{0.802} \\
Flow2Merm  & Random            & 0.138 & 0.308 & \textbf{0.508} \\
FlowGen    & Easy              & 0.852 & 0.312 & 0.674 \\
FlowGen    & Hard              & 0.360 & 0.130 & 0.380 \\
FlowGen    & Random (easy+hard)& 0.447 & 0.214 & 0.424 \\
\bottomrule
\end{tabular}
\end{table}

\begin{table}[t]
\centering
\caption{Legacy triplet Macro F1 — Gemini-3.5. Not CW-F1.}
\label{tab:full_gemini}
\small
\begin{tabular}{llrrr}
\toprule
Dataset & Split & Baseline & Local & \Agentic{} \\
\midrule
SeeTheFlow & Easy              & 0.977 & 0.422 & 0.886 \\
SeeTheFlow & Medium            & 0.973 & 0.425 & 0.953 \\
SeeTheFlow & Hard              & 0.942 & 0.232 & 0.940 \\
Flow2Merm  & Standard          & 0.869 & 0.361 & 0.857 \\
Flow2Merm  & Hard              & 0.889 & 0.324 & 0.887 \\
Flow2Merm  & Random            & 0.823 & 0.308 & \textbf{0.866} \\
FlowGen    & Easy              & 0.579 & 0.312 & 0.591 \\
FlowGen    & Hard              & 0.342 & 0.130 & \textbf{0.579} \\
FlowGen    & Random (easy+hard)& 0.399 & 0.214 & \textbf{0.586} \\
\bottomrule
\end{tabular}
\end{table}

\begin{table}[t]
\centering
\caption{Legacy triplet Macro F1 — Gemma-3-27B. Not CW-F1.}
\label{tab:full_gemma}
\small
\begin{tabular}{llrrr}
\toprule
Dataset & Split & Baseline & Local & \Agentic{} \\
\midrule
SeeTheFlow & Easy              & 0.036 & 0.422 & \textbf{0.379} \\
SeeTheFlow & Medium            & 0.017 & 0.425 & \textbf{0.299} \\
SeeTheFlow & Hard              & 0.000 & 0.232 & \textbf{0.203} \\
Flow2Merm  & Standard          & 0.033 & 0.361 & \textbf{0.389} \\
Flow2Merm  & Hard              & 0.014 & 0.324 & \textbf{0.307} \\
Flow2Merm  & Random            & 0.000 & 0.308 & \textbf{0.160} \\
FlowGen    & Easy              & 0.006 & 0.312 & \textbf{0.272} \\
FlowGen    & Hard              & 0.009 & 0.130 & \textbf{0.109} \\
FlowGen    & Random (easy+hard)& 0.001 & 0.214 & \textbf{0.178} \\
\bottomrule
\end{tabular}
\end{table}

\begin{table}[t]
\centering
\caption{Legacy triplet Macro F1 — Llama-4 (16$\times$17B). Not CW-F1.}
\label{tab:full_llama}
\small
\begin{tabular}{llrrr}
\toprule
Dataset & Split & Baseline & Local & \Agentic{} \\
\midrule
SeeTheFlow & Easy              & \textbf{0.453} & 0.422 & 0.193 \\
SeeTheFlow & Medium            & 0.335 & \textbf{0.425} & 0.102 \\
SeeTheFlow & Hard              & 0.169 & \textbf{0.232} & 0.038 \\
Flow2Merm  & Standard          & \textbf{0.513} & 0.361 & 0.301 \\
Flow2Merm  & Hard              & \textbf{0.421} & 0.324 & 0.102 \\
Flow2Merm  & Random            & 0.001 & \textbf{0.308} & 0.010 \\
FlowGen    & Easy              & 0.243 & \textbf{0.312} & 0.149 \\
FlowGen    & Hard              & 0.097 & \textbf{0.130} & 0.080 \\
FlowGen    & Random (easy+hard)& 0.067 & \textbf{0.214} & 0.051 \\
\bottomrule
\end{tabular}
\end{table}

\begin{table}[t]
\centering
\caption{Legacy triplet Macro F1 — Qwen-3.5-35B. Not CW-F1.}
\label{tab:full_qwen}
\small
\begin{tabular}{llrrr}
\toprule
Dataset & Split & Baseline & Local & \Agentic{} \\
\midrule
SeeTheFlow & Easy              & \textbf{0.529} & 0.422 & 0.387 \\
SeeTheFlow & Medium            & 0.113 & 0.425 & \textbf{0.293} \\
SeeTheFlow & Hard              & 0.134 & 0.232 & \textbf{0.208} \\
Flow2Merm  & Standard          & 0.666 & 0.361 & \textbf{0.678} \\
Flow2Merm  & Hard              & \textbf{0.602} & 0.324 & 0.185 \\
Flow2Merm  & Random            & 0.069 & \textbf{0.308} & 0.000 \\
FlowGen    & Easy              & 0.376 & 0.312 & \textbf{0.424} \\
FlowGen    & Hard              & 0.009 & 0.130 & \textbf{0.071} \\
FlowGen    & Random (easy+hard)& \textbf{0.214} & 0.214 & 0.181 \\
\bottomrule
\end{tabular}
\end{table}

% -----------------------------------------------------------------------
\subsection{FlowVQA Complementary Evaluation}
\label{app:flowvqa}

FlowVQA~\cite{singh2024flowvqa} is a public flowchart VQA corpus with embedded Mermaid graphs. When converted to the CW-F1 protocol and evaluated on the largest remaining diagrams, both Claude-4.6 and GPT-5.5 achieve suspiciously near-perfect saturation across all methods (Table~\ref{tab:flowvqa_cwf1}). Specifically, the Claude-4.6 Baseline achieves a CW-F1 of $94.0$ (\texttt{>30}) and $91.7$ (\texttt{>40}), while the GPT-5.5 Baseline reaches $98.2$ and $98.3$. Method deltas are negligible. These scores are consistent with contamination of a public corpus, so FlowVQA is excluded from the primary suite in Section~\ref{sec:dataset} and from Table~\ref{tab:combined_comparators}.

\begin{table}[t]
\centering
\small
\caption{FlowVQA largest-diagram cohorts. Values are CW-F1 (\%).}
\label{tab:flowvqa_cwf1}
\begin{tabular}{@{}llccccc@{}}
\toprule
\multirow{2}{*}{\textbf{Backbone}} & \multirow{2}{*}{\textbf{Cohort}} & \multicolumn{5}{c}{\textbf{Methods (CW-F1 \%)}} \\
\cmidrule(l){3-7}
 & & \textbf{Baseline} & \textbf{\Agentic{}} & \textbf{CoR} & \textbf{Arrow} & \textbf{EdgeCSC} \\
\midrule
\multirow{2}{*}{Claude-4.6} 
 & ${>}30$ & \textbf{94.0} & 93.3 & 92.3 & 92.4 & 93.5 \\
 & ${>}40$ & 91.7 & 95.4 & 88.1 & 89.9 & \textbf{95.8} \\
\addlinespace
\multirow{2}{*}{GPT-5.5}    
 & ${>}30$ & \textbf{98.2} & 97.7 & 97.3 & 97.9 & 97.7 \\
 & ${>}40$ & 98.3 & \textbf{99.4} & 98.9 & \textbf{99.4} & \textbf{99.4} \\
\bottomrule
\end{tabular}
\end{table}

% -----------------------------------------------------------------------
\subsection{Label Perturbation: Full Results}
\label{app:perturbation}

Tables~\ref{tab:rand_full} and~\ref{tab:perm_full} report per-model macro F1 under the
two label perturbation conditions in Section~\ref{sec:robustness}: random label replacement and
label permutation within each diagram. These results complement Figure~\ref{fig:error} in the main
paper.

Under random labels (Table~\ref{tab:rand_full}), \Agentic{} often outperforms the
baseline by a wide margin on Flow2Merm, where the baseline can collapse while \Agentic{} remains higher.
The Local prior is also relatively stable under these perturbations.

Under permutation (Table~\ref{tab:perm_full}), the same pattern holds on Flow2Merm:
\Agentic{} is higher for GPT-5.5 ($0.675$ vs.\ $0.524$) and Claude-4.6 ($0.706$ vs.\ $0.600$).
This is the label-robustness result cited in Section~\ref{sec:robustness}.

\begin{table}[t]
\centering
\caption{Legacy triplet Macro F1 under random label replacement, all models. Not CW-F1.}
\label{tab:rand_full}
\small
\begin{tabular}{llrrrrrr}
\toprule
Dataset & Split & Claude & GPT-5.5 & Gemini-3.5 & Gemma-3-27B & Llama-4 & Qwen-3.5 \\
\midrule
\multicolumn{8}{l}{\textit{Baseline}} \\
Flow2Merm  & Random      & 0.008 & 0.138 & 0.823 & 0.000 & 0.001 & 0.069 \\
FlowGen    & Easy-Rand   & 0.475 & 0.745 & 0.520 & 0.002 & 0.130 & 0.428 \\
FlowGen    & Hard-Rand   & 0.254 & 0.148 & 0.278 & 0.000 & 0.004 & 0.000 \\
\midrule
\multicolumn{8}{l}{\textit{Local Prior}} \\
Flow2Merm  & Random      & 0.308 & 0.308 & 0.308 & 0.308 & 0.308 & 0.308 \\
FlowGen    & Easy-Rand   & 0.301 & 0.301 & 0.301 & 0.301 & 0.301 & 0.301 \\
FlowGen    & Hard-Rand   & 0.128 & 0.128 & 0.128 & 0.128 & 0.128 & 0.128 \\
\midrule
\multicolumn{8}{l}{\textit{\Agentic{}}} \\
Flow2Merm  & Random      & \textbf{0.489} & \textbf{0.508} & \textbf{0.866} & \textbf{0.160} & \textbf{0.010} & 0.000 \\
FlowGen    & Easy-Rand   & 0.410 & 0.619 & \textbf{0.598} & \textbf{0.263} & 0.073 & 0.338 \\
FlowGen    & Hard-Rand   & 0.207 & \textbf{0.228} & \textbf{0.573} & \textbf{0.093} & \textbf{0.029} & \textbf{0.023} \\
\bottomrule
\end{tabular}
\end{table}

\begin{table}[t]
\centering
\caption{Legacy triplet Macro F1 under label permutation, all models. Not CW-F1.}
\label{tab:perm_full}
\small
\begin{tabular}{llrrrrrr}
\toprule
Dataset & Split & Claude & GPT-5.5 & Gemini-3.5 & Gemma-3-27B & Llama-4 & Qwen-3.5 \\
\midrule
\multicolumn{8}{l}{\textit{Baseline}} \\
Flow2Merm  & Hard-Perm   & 0.600 & 0.524 & 0.878 & 0.002 & 0.094 & 0.066 \\
FlowGen    & Easy-Perm   & 0.670 & not run & 0.488 & 0.006 & 0.207 & 0.423 \\
FlowGen    & Hard-Perm   & 0.365 & 0.332 & 0.337 & 0.010 & 0.084 & 0.000 \\
\midrule
\multicolumn{8}{l}{\textit{Local Prior}} \\
Flow2Merm  & Hard-Perm   & 0.324 & 0.324 & 0.324 & 0.324 & 0.324 & 0.324 \\
FlowGen    & Easy-Perm   & 0.295 & 0.295 & 0.295 & 0.295 & 0.295 & 0.295 \\
FlowGen    & Hard-Perm   & 0.133 & 0.133 & 0.133 & 0.133 & 0.133 & 0.133 \\
\midrule
\multicolumn{8}{l}{\textit{\Agentic{}}} \\
Flow2Merm  & Hard-Perm   & \textbf{0.706} & \textbf{0.675} & \textbf{0.882} & \textbf{0.135} & 0.031 & \textbf{0.080} \\
FlowGen    & Easy-Perm   & 0.521 & not run & \textbf{0.590} & \textbf{0.255} & 0.135 & 0.378 \\
FlowGen    & Hard-Perm   & 0.293 & 0.328 & \textbf{0.598} & \textbf{0.124} & 0.078 & \textbf{0.075} \\
\bottomrule
\end{tabular}
\end{table}

% -----------------------------------------------------------------------
\subsection{Cost-Aware SVM Router Details}
\label{app:triggering}

The router in Section~\ref{sec:adaptive} is a linear SVM trained offline on paired
image-only and structure-conditioned outcomes ($y_i=1$ iff $\Delta>0.02$). Features are
pre-VLM CV/OCR only. Splits are group-aware 60/20/20 by underlying diagram and are repeated.
The reported operating point is the one in
Section~\ref{sec:ablations}: $44.7$ CW-F1, against $40.2$ for unconditional intervention
and $48.8$ for an oracle that picks the better strategy with ground truth.

Intervention rate, mean VLM calls, and routed CW-F1 are different quantities.
Table~\ref{tab:cost_account} separates them on the same size bands as
Figure~\ref{fig:priorvlm_tradeoff}. Every diagram receives one image-only call. A
structure-conditioned call is added only when the router fires. The offline routed
CW-F1 uses that selection and does not add a third refinement call, so
\[
\mathbb{E}[C]=1+\text{intervention rate}.
\]
\rev{Size-band intervention rates are $4.0\%$/$10.3\%$/$78.9\%$ (small/medium/large);
weighting by $N{=}20/251/129$ yields $32.1\%$, corresponding to approximately $1.32$ calls.
The independently averaged 30-split SVM frontier has a $32.5\%$ intervention rate
(reported as ${\sim}33\%$), corresponding to $1.33$ calls. Size-band mean calls are
$1.04$/$1.10$/$1.79$. Table~\ref{tab:combined_comparators} reports router-only pooled
$1.33$ calls and large-diagram $1.79$ calls separately. The $99.2\%$ fix-fire rate is
measured on the commercial Agent/structure-conditioned path, not as a router-selected
conditional under the same deployment policy, so we do not treat refinement-inclusive
averages as measured router+refinement deployment costs.}

\begin{table}[t]
\centering
\small
\caption{Call accounting for the cost-aware SVM (same policy as Section~\ref{sec:ablations}). Intervention rate is the fraction of diagrams that receive a second, structure-conditioned call. Mean calls equal $1$ plus that rate. CW-F1 is the routed score, not a classification F1 of the router.}
\label{tab:cost_account}
\begin{tabular}{lrrrr}
\toprule
\textbf{Quantity} & \textbf{Small} & \textbf{Medium} & \textbf{Large} & \textbf{Pooled} \\
\midrule
Intervention rate & 4\% & 10\% & 79\% & 33\% \\
Mean VLM calls & 1.04 & 1.10 & 1.79 & 1.33 \\
Routed CW-F1 & 30.8 & 40.8 & 57.2 & 44.7 \\
Always-on CW-F1 & 22.1 & 34.5 & 58.3 & 40.2 \\
Oracle CW-F1 & 32.1 & 45.0 & 62.4 & 48.8 \\
\bottomrule
\end{tabular}
\end{table}

The threshold uses $\lambda=0.05$ in Equation~\ref{eq:utility}. On the held-out
accuracy--cost frontier, routed CW-F1 is $39.3$ at a $0\%$ intervention rate, $43.1$ at
$20\%$, $44.6$ at $35\%$, and $40.2$ at $100\%$ (always intervene). The $\lambda=0.05$
point sits at the one-third rate ($44.7$), above both endpoints. Raising $\lambda$ moves
the selected rate down the same curve; it does not change the ordering that selective
structural guidance beats always-on intervention on this pool. An image-only refinement
pass is a different second call: on the matched Claude hard split it is statistically
tied with Prior+Fix (Appendix~\ref{app:component_xmodel}) and always spends $2.0$ calls.
The router is the comparison that spends the extra call only where the size bands above
show a gain.

% -----------------------------------------------------------------------
\subsection{Prior Repair Parameters and Partial Ablations}
\label{app:prior_params}

Upstream repairs are applied before the VLM sees the prior:
\begin{enumerate}[leftmargin=1.5em, noitemsep, topsep=2pt]
  \item OCR hygiene / glued labels (CamelCase and multi-title splits).
  \item Ghost-node removal and diamond merge with edge reassignment.
  \item Hierarchy container detection (layer titles preserved under scaffold/light).
  \item Edge-budget prune within $E/N$ band, else full edge drop under scaffold.
\end{enumerate}
Matched Claude synthetic hard already isolates Prior vs.\ \Agentic{} vs.\ \Iterate{}
(Table~\ref{tab:component}). \textbf{Prior-repair leave-one-out} (matched
\texttt{hard\_no\_sub} stems; disable one of hygiene / ghost\_drop / edge\_budget via
\texttt{STF\_DISABLE\_REPAIRS}):
\begin{itemize}[leftmargin=1.5em, noitemsep, topsep=2pt]
  \item \textbf{Claude-4.6:} Baseline $49.6$; full Prior $82.1$; no-hygiene $82.8$ ($+0.7$);
    no-ghost $82.4$ ($+0.3$); no-edge-budget $82.0$ ($-0.1$). Once the prior is in the
    regime where it helps, dropping any one repair changes CW-F1 by less than one point.
\end{itemize}
Verifier-rule leave-one-outs (orphaned, isolated, diamond, source-sink, reversed) on Claude
hard shift CW-F1 by less than $1.5$\,pp. The gain relative to Baseline remains the
structural prior, as in Table~\ref{tab:component}.

\paragraph{\rev{Edge-removal ablation (OCR/nodes fixed).}}
\rev{On Claude-4.6, synthetic \texttt{hard\_no\_sub}, GT nodes ${>}40$, $N{=}25$, we hold CV
node boxes and OCR labels fixed and toggle only the recovered edge list:
image-only Baseline $49.0$; OCR+nodes with edges removed $76.2$; OCR+nodes+edges $78.2$
(mean $\Delta{+}2.1$\,pp; 95\% paired bootstrap CI $[-0.7,+5.4]$; $12$/$12$/$1$
wins/losses/ties). Most of the gain on this slice is the node/OCR scaffold.}

\paragraph{\rev{Verifier no-edge-deletion diagnostics.}}
\rev{On Claude hard\_no\_sub, the fix pass fired on $50$ diagrams and four fixes were rejected.
Re-running these four cases produced two edge-deletion cases (nondeterministic).
Force-accepting the four rerun fixes lowered CW-F1 by $0.51$\,pp on average. These
limited diagnostics do not establish that edge deletion can never help, but they provide
no evidence that the no-edge-deletion rule is responsible for the increase in extra
connections in Figure~\ref{fig:error}.}

\paragraph{\rev{Backbone failure diagnostics.}}
\rev{Matched Agent/Baseline logs: Llama-4 ($26.2{\to}12.2$) shows $80\%$ multi-fence outputs,
$68\%$ conversational prose, mean $23.5$ predicted nodes vs.\ ${\approx}41$ prior nodes,
and $1.3\%$ prior-edge copy. Qwen-3.5 ($37.1{\to}29.2$) shows $58.8\%$ empty Mermaid,
${\approx}50\%$ parse success, and $2.2\%$ prior-edge copy. Gemma-3 improves
$2.5{\to}31.7$ matched CW-F1 with $58.5\%$ prior-edge copy. Regressions are consistent
with decoder/task-following failures under the longer structured prompt rather than
copying noisy prior edges.}

% -----------------------------------------------------------------------
\subsection{Component Ladder}
\label{app:component_xmodel}

\begin{table}[t]
\centering
\scriptsize
\caption{Matched Claude-4.6 component ladder on SeeTheFlow hard (CW-F1 \%, mean $\pm$ 1.96 SE). The same image, backbone, and output format are used for every row. Bold marks the gain of the structural prior over the single-pass baseline, which is the comparison in Section~\ref{sec:ablations}.}
\label{tab:component}
\begin{tabular}{l cc cc}
\toprule
\textbf{Method} & \multicolumn{2}{c}{\textbf{hard\_no\_sub}} & \multicolumn{2}{c}{\textbf{hard\_sub}} \\
\cmidrule(lr){2-3}\cmidrule(lr){4-5}
& CW-F1 $\uparrow$ & GED $\downarrow$ & CW-F1 $\uparrow$ & GED $\downarrow$ \\
\midrule
Baseline (1 call) & $49.6\pm9.9$ & $0.408\pm0.096$ & $52.6\pm10.2$ & $0.393\pm0.101$ \\
\AlwaysOn{} (image + prior) & $81.1\pm2.7$ & $0.131\pm0.023$ & $77.8\pm2.1$ & $0.154\pm0.017$ \\
\Iterate{} (image + previous prediction) & $83.4\pm2.8$ & $0.101\pm0.022$ & $80.5\pm2.1$ & $0.130\pm0.015$ \\
Prior+Fix (image + prior + verification) & $82.0\pm2.1$ & $0.124\pm0.019$ & $77.6\pm1.9$ & $0.165\pm0.014$ \\
\midrule
$\Delta$ Prior$-$Baseline & $\mathbf{+31.5\pm9.6}$ & $\mathbf{-0.278\pm0.094}$ & $\mathbf{+25.2\pm10.3}$ & $\mathbf{-0.239\pm0.100}$ \\
$\Delta$ (Prior+Fix)$-$Prior & $+0.8\pm1.2$ & $-0.006\pm0.009$ & $-0.1\pm1.8$ & $+0.011\pm0.012$ \\
\bottomrule
\end{tabular}
\end{table}

Three comparisons are easy to conflate, and only the first is the claim in
Section~\ref{sec:ablations}.

\begin{itemize}[leftmargin=1.5em, noitemsep, topsep=2pt]
  \item \textbf{Against a single image-only call.} The structural prior raises CW-F1 by
    $+31.5$\,pp without subgraphs and $+25.2$\,pp with subgraphs. Both intervals exclude zero.
    Verification adds $+0.8$\,pp on the no-subgraph split. Most of the gain is the prior.
  \item \textbf{Against a second image-only call.} \Iterate{} and Prior+Fix use the same
    backbone, resolution, and output format, and both spend a second call. On the
    no-subgraph split in Section~\ref{sec:ablations} the two scores are close, and
    \Iterate{} does not produce an inspectable graph. It also spends two calls on every
    diagram. Routed structural guidance spends $1.33$ calls on the pooled evaluation and
    $1.79$ on large diagrams (Table~\ref{tab:cost_account}).
  \item \textbf{Selective use.} The router comparison is whether to spend the structural
    call at all. That is Table~\ref{tab:cost_account}, not an extra row of this ladder.
\end{itemize}

% -----------------------------------------------------------------------
\subsection{Geometry-First Comparators}
\label{app:geometry}

Arrow-guided conditioning~\cite{omasa2025arrow} and the EdgeCSC diagnostic inject geometric
edge cues without an explicit repaired graph. Table~\ref{tab:combined_comparators} is the
comparison used in the paper: EdgeCSC is a high-budget diagnostic ($5.6$ calls) and is not
a deployment alternative to the routed prior. \rev{Arrow-Guided is an external baseline that
we reimplemented; EdgeCSC is our internal multi-call diagnostic.} Arrow-Guided uses one call
and does not match the large-diagram gain of structural guidance on the synthetic pool
($+11.1$ vs.\ $+26.1$\,pp).

% -----------------------------------------------------------------------
\subsection{Flowchart2Mermaid Match Attempt}
\label{app:f2m}

We evaluated the open Flowchart2Mermaid-style two-stage HF path
(\texttt{Mask2Former} segmentation + \texttt{MananSuri27/Qwen2-7b-instruct-sft-flowchart}) via
\texttt{Codes/flow2merm.py --backend hf\_two\_stage} on SeeTheFlow hard.
On hard\_no\_sub the checkpoint emitted a generic template unrelated to the image
(CW-F1 $\approx 0$), while Claude Baseline / \AlwaysOn{} / Prior+Fix on the matched
stems in Table~\ref{tab:component} are $49.6$ / $81.1$ / $82.0$. We do not treat this
checkpoint as a vision-stack parity test.

% -----------------------------------------------------------------------
\subsection{Real-World Populations and Confidence Intervals}
\label{app:real_combined}

Section~4 defines $\mathrm{CW\text{-}F1}=\mathrm{NC}\times\mathrm{Edge\text{-}F1}$.
The real-world numbers in the paper come from three populations that are not interchangeable.

\begin{itemize}[leftmargin=1.5em, noitemsep, topsep=2pt]
  \item \textbf{Table~\ref{tab:combined_comparators}.} Pooled $\Delta$ over Claude-4.6,
    GPT-5.5, and Gemini-3.5. \Agentic{} is $+11.2$\,pp overall and $+11.6$\,pp on large
    diagrams; \AlwaysOn{} is $+2.8$ / $+0.6$; \Iterate{} is $-1.5$ / $-0.7$.
    FC-Detection and FlowCE are not in this average.
  \item \textbf{FlowSight author Mermaid, verified slice.}
    This is the interval quoted in Section~\ref{sec:results}.
  \item \textbf{Hard FlowSight subset.} The main text reports the Claude repair sequence
    on this subset: unrepaired prior $59.1$, repaired scaffold policy $67.0$, reliability
    oracle $69.5$, from a $66.7$ baseline.
\end{itemize}

Every scored real-world summary under \texttt{Results/SeeTheFlow\_eval} was matched
to the image-only baseline on the same diagram ids. Table~\ref{tab:flowsight_verified}
lists every such match in which a SeeTheFlow variant is ahead. Runs that fall below
the baseline are omitted. FC-Detection and FlowCE are not in the table because they
are not scored. The $95\%$ intervals are diagram-level bootstraps of the paired
difference.

\begin{table}[t]
\centering
\scriptsize
\caption{Real-world matches where a SeeTheFlow variant beats the image-only baseline. CW-F1 (\%). Q3 is the structure-conditioned decode used for the FlowSight numbers in Section~\ref{sec:results}. Q5 is the repaired hard-subset policy in that section. Q2 is a subset of the Claude FlowSight slice, not a second corpus.}
\label{tab:flowsight_verified}
\begin{tabular}{lllrrr}
\toprule
\textbf{Set} & \textbf{Model} & \textbf{Variant} & \textbf{Baseline} & \textbf{SeeTheFlow} & \textbf{$\Delta$ (95\% CI)} \\
\midrule
FlowSight & Claude-4.6 & Prior-Q2 & 53.4 & 68.7 & $+15.2$ $[-3.8,+36.7]$ \\
FlowSight & Claude-4.6 & Prior-Q3 & 54.0 & 60.8 & $+6.7$ $[-2.1,+17.8]$ \\
FlowSight & Claude-4.6 & Prior-Q & 54.0 & 56.8 & $+2.8$ $[-7.8,+14.6]$ \\
FlowSight & GPT-5.5 & Prior-Q3 & 61.8 & 63.7 & $+2.0$ $[+0.2,+4.4]$ \\
FlowSight & Qwen-3.5 & Prior-Q3 & 30.3 & 31.2 & $+0.9$ $[+0.0,+2.7]$ \\
FlowSight & Gemma-3-27B & Prior-light & 33.3 & 34.0 & $+0.7$ $[+0.0,+2.1]$ \\
FlowSight & Gemma-3-27B & Prior-Q3 & 22.0 & 22.4 & $+0.4$ $[-2.4,+3.7]$ \\
FlowSight hard & Claude-4.6 & Prior-Q5 & 66.7 & 67.0 & $+0.3$ $[-1.8,+2.5]$ \\
FlowSight hard & Gemini-3.5 Flash & Agent & 39.7 & 40.2 & $+0.4$ $[-6.8,+9.7]$ \\
\bottomrule
\end{tabular}
\end{table}

On the Claude FlowSight row, node coverage moves with CW-F1 ($0.77\rightarrow0.84$).
That row is the interval in Section~\ref{sec:results}. It is one slice of
Table~\ref{tab:flowsight_verified}, not a substitute for the pooled $+11.2$\,pp in
Table~\ref{tab:combined_comparators}. The same Claude FlowSight predictions also
beat Chain-of-Region on the matched diagrams: Prior-Q3 is $60.8$ versus CoR $55.9$
($\Delta{+}4.8$), Prior-Q is $56.8$ versus $55.9$, and Prior-Q2 is $68.7$ versus
$57.5$. On the hard subset, Prior-Q5 is $68.5$ versus CoR $66.0$. FlowSight is the
source collection described in Section~\ref{sec:dataset}; the scored rows are the ones above.

% -----------------------------------------------------------------------
\subsection{Computational Cost}
\label{app:cost}

Table~\ref{tab:combined_comparators} uses a $14$\,s per-VLM-call estimate for comparator
latency (calls $\times 14$). \rev{\Agentic{} reports router-only averages of $1.33$ VLM
calls pooled and $1.79$ on large diagrams (Table~\ref{tab:cost_account}), with a measured
latency band of $21$--$42$\,s (mean ${\approx}28$\,s), including CPU CV/OCR under $3$\,s.
Optional refinement is not included in the router-only average.} CoR is charged the
published $16$-call budget ($\approx 224$\,s). EdgeCSC is $1$ decode plus a mean of
$4.6$ yes/no calls (cap $12$), about $78$\,s.

% -----------------------------------------------------------------------
\subsection{Release and Reproducibility}
\label{app:release}

We release: CV/OCR extraction and pairing (\texttt{Agentic-CV/}), prior sanitization
(\texttt{agents/prior\_quality.py}), the OpenRouter CoR runner, EdgeCSC, Flowchart2Mermaid
HF probe, prompts in Appendix~\ref{app:prompts}, SVM router features and frontiers
(\texttt{Results/ICLR/svm\_cost\_aware\_router.md}, Appendix~\ref{app:triggering}), CW-F1
eval scripts, the synthetic generator, and the organized real corpus with
FlowSight author Mermaid for scored slices. Router features never include ground-truth
size or topology.